\documentclass{article}

\usepackage{amsmath}
\usepackage{enumitem}
\usepackage{graphicx}
\usepackage{makecell}
\usepackage[ruled,vlined]{algorithm2e}
\SetKw{KwBy}{by}
\usepackage[preprint]{neurips_2023}

\usepackage[utf8]{inputenc} 
\usepackage[T1]{fontenc}    
\usepackage{hyperref}       
\usepackage{url}            
\usepackage{booktabs}       
\usepackage{amsfonts}       
\usepackage{nicefrac}       
\usepackage{microtype}      
\usepackage{xcolor}         
\usepackage{tikz}
\usetikzlibrary{arrows.meta, positioning, fit, backgrounds, calc, decorations.pathreplacing}
\usepackage{pgfplots}
\pgfplotsset{compat=1.17}

\title{Fused PointConv: High-Performance Point Cloud Processing via Kernel Fusion and Inverse KNN Index Mapping}

\author{%
  Logeswaran Sivakumar \\
  Oregon State University\\
  Corvallis, OR, USA\\
  \texttt{sivakuml@oregonstate.edu} \\
  \And
  Stefan Lee \\
  Oregon State University\\
  Corvallis, OR, USA\\
  \texttt{leestef@oregonstate.edu} \\
  \And
  Li Fuxin \\
  Oregon State University\\
  Corvallis, OR, USA\\
  \texttt{lif@oregonstate.edu} \\
}

\begin{document}

\maketitle

\begin{abstract}
Computing discrete convolution on a point cloud is a core operation in point-based networks. But its practical performance is limited by memory traffic and GPU under-utilization rather than computation. Standard implementations fragment the operator into separate neighborhood-aggregation, kernel-weighting, and linear-projection stages, materializing every intermediate tensor in global memory and relying on atomic operations during backpropagation. We address these bottlenecks with three optimizations: (1) a fused kernel pipeline that combines all PointConv stages, staging intermediates in on-chip shared memory; (2) an inverse KNN index mapping that precomputes, for each input point, the output points that reference it, turning the atomic gradient scatter from the backward pass into a conflict-free gather; and (3) tensorized computation via CUTLASS batched GEMMs. On an NVIDIA H100, evaluated on point clouds of up to 400,000 points, our approach achieves up to $1.9\times$ faster forward and $1.6\times$ faster backward execution than unfused baselines ($1.8\times$ at the kernel level in both passes), while sustaining full kernel occupancy and reducing backward-pass DRAM traffic by $15\,\%$. These improvements enable scalable, high-performance point cloud learning for demanding 3D perception workloads.
\end{abstract}

\section{Introduction}
Point cloud processing is the backbone of 3D perception in applications such as autonomous driving and robotic manipulation. Unlike structured 2D images, point clouds are inherently irregular, unordered and sparse, posing significant challenges for efficient deep learning operations. PointConv is an approach to efficiently compute discretized  convolution on a point cloud, that aggregates features from irregular neighborhoods to model spatial relationships. While theoretically powerful, PointConv's practical efficiency lags far behind its potential. PointConv is bottlenecked not by floating-point operations (FLOPs) but by memory access patterns and kernel launch overheads. Existing implementations fragment computation into isolated stages - neighborhood gathering, kernel weighting, and linear-layer projection, resulting in redundant memory transfers, atomic-operation bottlenecks during backpropagation, and underutilization of modern GPU architectures. These inefficiencies severely impact performance as point clouds scale to hundreds of thousands of points, limiting real-time applications and model scalability.
Modern GPUs such as the NVIDIA H100 offer enormous compute throughput (67 TFLOPS FP32) and memory bandwidth (3.35 TB/s HBM3)~\citep{nvidia2022hopper}. Standard PointConv implementations underutilize this potential because of three inefficiencies: redundant I/O generating $3$--$4\times$ unnecessary DRAM traffic, serialized gradient updates via non-coalesced \texttt{atomicAdd} operations, and poor compute utilization with inconsistent kernel occupancy (25-100\%). These issues highlight the need for an IO-aware kernel design to approach peak performance.
To address these challenges, we note PointConv as a memory-bound problem and optimize it through three key principles. First, we implement kernel fusion by combining neighborhood aggregation, kernel weighting, and linear layer operations into a single CUDA kernel, which eliminates intermediate memory staging and reduces global memory traffic. This approach uses CUDA principles such as shared-memory caching and reduced thread divergence, keeping intermediate results in fast SRAM rather than writing to global memory. Second, we precompute an inverse KNN index mapping during the forward pass, thereby eliminating atomic updates and thread divergence during gradient computation, which reduces backward-pass latency by $1.6\times$. Third, we improve compute utilization by structuring the computation as a warp-synchronous GEMM using CUTLASS, achieving up to $1.9\times$ faster forward runtime than the standard implementation.

In summary, our contributions are:
\begin{itemize}[leftmargin=*]
  \item \textbf{Fused forward pipeline.} A PointConv $+$ Linear forward pass that gathers each neighborhood once and executes both the convolution and the projection as CUTLASS GEMMs with SRAM-staged intermediates, sustaining $100\,\%$ kernel occupancy (Sec.~\ref{sec:forward}).
  \item \textbf{Inverse KNN index mapping.} A three-stage CUDA construction of inverse neighbor indices that turns the backward pass's atomic gradient scatter into a conflict-free gather (Secs.~\ref{knn_inv_ind} and~\ref{sec:backward_algorithms}); the construction itself runs $150$--$1200\times$ faster than a PyTorch baseline.
  \item \textbf{Analysis and evaluation.} A first-order DRAM-traffic and roofline analysis locating both implementations relative to the H100's compute--memory balance point (Sec.~\ref{emp_val}), and benchmarks on point clouds of up to $400{,}000$ points showing up to $1.9\times$ forward and $1.6\times$ backward speedups (Sec.~\ref{experiments}).
\end{itemize}

\section{Related Work}
\label{related_work}

\paragraph{Point-based networks}
PointNet~\citep{qi2017pointnet} introduced permutation-invariant learning directly on point sets through shared per-point MLPs and global max-pooling, and PointNet++~\citep{qi2017pointnet++} added hierarchical local aggregation; both, however, lose fine-grained geometric detail in their pooling steps. Continuous convolution operators address this: PointConv~\citep{wu2019pointconv} approximates the convolution kernel with an MLP over relative neighbor coordinates combined with density estimation, and KPConv~\citep{thomas2019kpconv} correlates neighborhoods against learnable kernel points. PointConvFormer~\citep{wu2023pointconvformer} augments PointConv-style aggregation with attention-based neighborhood filtering. Point Transformer V3~\citep{wu2024ptv3} serializes the point cloud along space-filling curves and applies attention within large patches, and obtains better accuracy than PointConv-based networks on standard 3D benchmarks. PointConv nevertheless remains a lightweight alternative that obtains good accuracy with less computation. Because its kernel is a learned continuous function of relative position, it can also interpolate features to query points that do not belong to the original point cloud, which transformer approaches cannot do because they attend only among existing points.The naive point convolution  implementation incurs an $O(N \cdot K \cdot C_{\mathrm{in}} \cdot C_{\mathrm{out}})$ memory footprint, with $N$ points, $K$ neighbors per point, and $C_{\mathrm{in}}$, $C_{\mathrm{out}}$ input and output channels; PointConv summation reordering (Sec.~\ref{background}) reduces this substantially, but the resulting GPU pipelines remain fragmented into gather, weighting, and projection stages with materialized intermediates, and their backward passes rely on serialized \texttt{atomicAdd} gradient scatter. Our work targets this gap with   optimizations that improve the CUDA implementation of PointConv.

\paragraph{IO-aware kernel fusion}
FlashAttention~\citep{dao2022flashattention} demonstrated that attention is memory-bound and that fusing its stages into a single tiled kernel whose intermediates stay in on-chip SRAM yields large wall-clock gains; FlashAttention-2 and FlashAttention-3~\citep{dao2023flashattention2fasterattentionbetter, shah2024flashattention3fastaccurateattention} refined the work partitioning and exploited the asynchronous execution in the NVIDIA Hopper architecture. We apply the same design philosophy to point cloud convolution, where irregular, data-dependent neighborhoods, rather than regular sequence tiles, dictate the data movement, and where the backward pass additionally suffers from atomic gradient scatter. 

\paragraph{GPU engines for sparse 3D data}
A complementary line of work accelerates sparse \emph{voxel} convolutions: MinkowskiEngine~\citep{choy2019minkowski} generalizes sparse convolution to arbitrary dimensions, spconv~\citep{yan2018second} introduced sparsely embedded convolution for 3D detection, and TorchSparse~\citep{tang2022torchsparse} optimizes the gather-GEMM-scatter dataflow. These engines target discrete convolutions on voxelized data, which is distinctly different from point convolutions because the results of discrete convolutions need to be scattered back to the original locations, whereas point convolutions do not need this scatter step. On the other hand, discrete convolution does not incur atomic operations in the backward pass because their weight parameters are defined on locations directly, such that each neighbor has exact correspondence to a set of weight parameters. In point convolutions, the weight parameters are instead dependent on all neighbors, creating a racing condition. In this paper, we optimize the continuous point-based PointConv operator, covering both the forward pass and an atomic-free backward pass.

\section{Background: PointConv}
\label{background}

PointConv~\citep{wu2019pointconv} is a translation-invariant and permutation-invariant convolutional operator designed to process irregular and unordered 3D point clouds by generalizing traditional convolution to arbitrary continuous domains. Unlike grid-based sparse convolutions~\citep{graham2017submanifold,choy2019minkowski} that can also be applied to point clouds, PointConv utilizes the discretization of a continuous function over the local coordinates of neighboring points. Specifically, for a point $\mathbf{p}$ with neighborhood $\mathcal{N}(\mathbf{p})$, the output feature is computed as:

\begin{equation}
\mathbf{x}'_\mathbf{p} = \sum_{\mathbf{p}_i \in \mathcal{N}(\mathbf{p})} \mathbf{w}(\mathbf{p}_i - \mathbf{p}) \mathbf{x}(\mathbf{p}_i),
\end{equation}

where $\mathbf{w}(\mathbf{p}_i - \mathbf{p})$ is a weight function approximated by a Multi-Layer Perceptron (MLP) that takes the relative position $(\mathbf{p}_i - \mathbf{p})$ as input and $\mathbf{x}(\mathbf{p}_i)$ represents the input features of the neighboring point $\mathbf{p}_i$.
However, the naive implementation of PointConv is memory intensive, requiring storage proportional to $O(N \cdot K \cdot C_{\mathrm{in}} \cdot C_{\mathrm{out}})$, where $N$ is the number of points, $K$ is the neighborhood size and $C_{\mathrm{in}}$, $C_{\mathrm{out}}$ are the input and output feature dimensions, respectively. To mitigate this, an efficient reformulation was proposed in the original PointConv work~\citep{wu2019pointconv} and adopted by subsequent point-based architectures~\citep{wu2023pointconvformer}:

\begin{equation}
\mathbf{x}'_\mathbf{p} = \mathbf{W}_{\mathrm{lin}}  \left( \sum_{\mathbf{p}_i \in \mathcal{N}(\mathbf{p})} \mathbf{h}(\mathbf{p}_i - \mathbf{p})  \mathbf{x}(\mathbf{p}_i)^\top \right),
\end{equation}

where $\mathbf{h}(\mathbf{p}_i - \mathbf{p}) \in \mathbb{R}^{C_{\mathrm{mid}}}$ is the output of the penultimate layer of the MLP, usually of $8-16$ dimensions, and $\mathbf{W}_{\mathrm{lin}}$ is a linear layer weight matrix. This approach reduced the memory footprint to $O(N \cdot K \cdot C_{\mathrm{mid}})$, with $C_{\mathrm{mid}} \ll C_{\mathrm{in}} \cdot C_{\mathrm{out}}$. To further improve generalization performance, sometimes an MLP on $\mathbf{p}_i - \mathbf{p}$ is also concatenated as features:

\begin{equation}
\label{eq:pconv_concat}
\mathbf{x}'_\mathbf{p} = \mathbf{W}_{\mathrm{lin}}  \left( \sum_{\mathbf{p}_i \in \mathcal{N}(\mathbf{p})} \mathbf{h}(\mathbf{p}_i - \mathbf{p})  [\mathbf{x}(\mathbf{p}_i); \mathbf{g}(\mathbf{p}_i - \mathbf{p})] ^\top \right),
\end{equation}
with $\mathbf{g}(\cdot) \in \mathbb{R}^{C_{\mathrm{add}}}$ an output of $16-32$ dimensions.

In the rest of the paper, $\mathbf{p}_i$ with $0 \le i < N$ denotes an input point and $\mathbf{p}_n$ with $0 \le n < N_{\mathrm{out}}$ a point at which the output is computed. Each output point $\mathbf{p}_n$ has a neighborhood $\mathcal{N}(\mathbf{p}_n)$ of $K$ input points. We write $[\mathbf{v}]_c$ for the $c$-th component of a vector $\mathbf{v}$, and drop the points when referring to a quantity for all points at once, e.g., $\mathbf{h}$ for all $\mathbf{h}(\mathbf{p}_i - \mathbf{p}_n)$. The linear layer also has a bias $\mathbf{b}_{\mathrm{lin}}$, which is omitted from the equations above.

Despite these improvements, traditional PointConv implementations still suffer from fragmented computation stages - neighborhood aggregation, kernel weighting, and an unfused linear layer, leading to redundant memory accesses and underutilization of GPU resources. Drawing inspiration from FlashAttention~\citep{dao2022flashattention, dao2023flashattention2fasterattentionbetter, shah2024flashattention3fastaccurateattention} optimization in transformer models, which fuses multiple operations into a single kernel to improve memory efficiency and computational throughput, we adopt a similar strategy for PointConv. By coalescing all stages of PointConv into a single compute pipeline, we eliminate intermediate memory staging between stages, reducing global-memory round-trips. This fused implementation uses shared memory caching and coalesced memory access patterns, allowing intermediate results to reside in fast on-chip memory (SRAM) rather than being written to and read from global memory. Consequently, we achieve substantial improvements in both memory efficiency and computational performance, enabling scalable, high-performance point cloud learning suitable for real-time applications.

\section{Fused PointConv}
\label{fused_pconv}

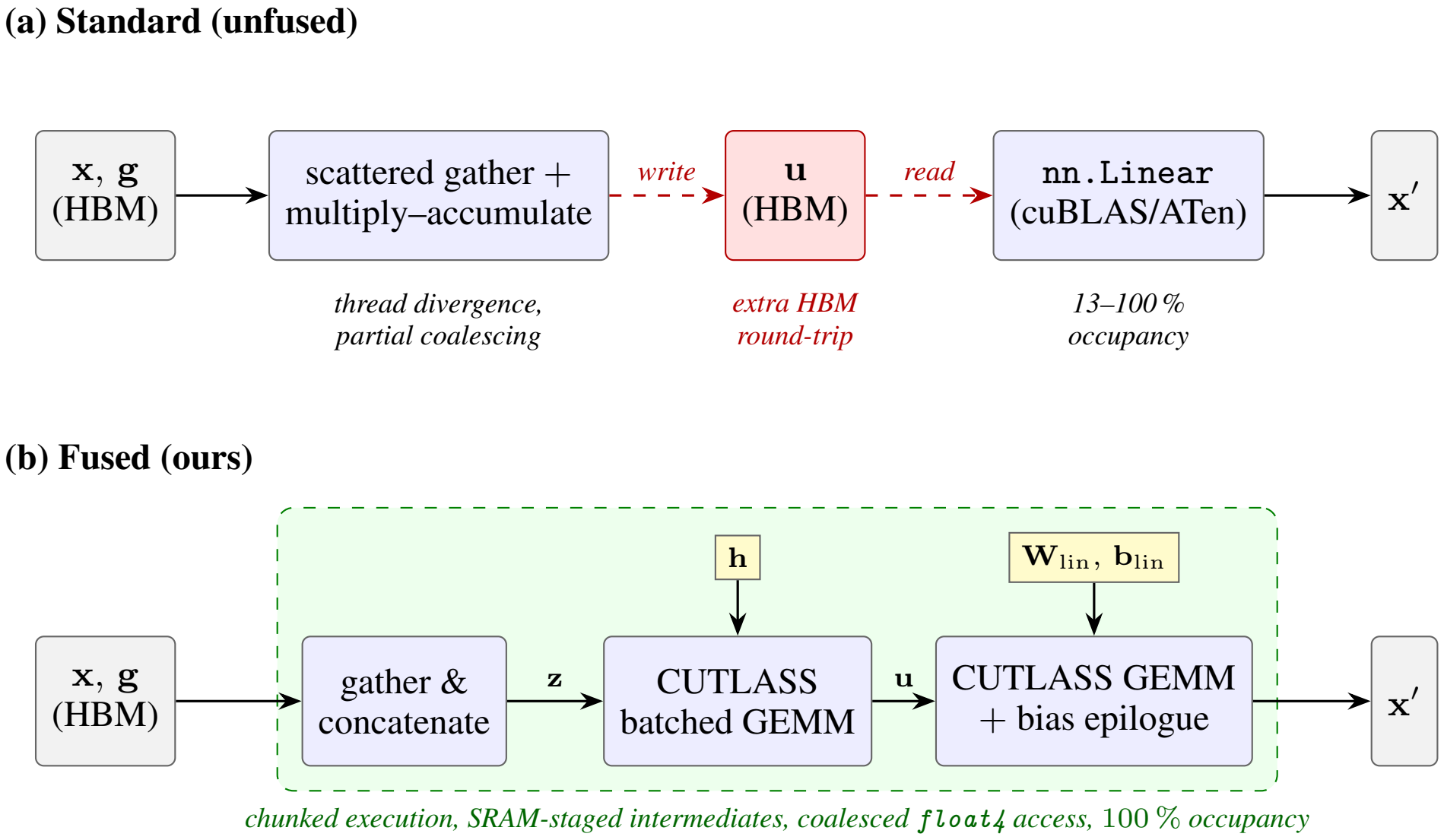
\begin{figure}[t]
  \centering
  \begin{tikzpicture}[
      font=\footnotesize,
      stage/.style={draw=black!60, rounded corners=2pt, align=center, minimum height=3.2em, inner sep=4pt, fill=blue!7},
      data/.style={draw=black!60, rounded corners=2pt, align=center, minimum height=3.2em, inner sep=4pt, fill=black!5},
      hbmbox/.style={draw=red!70!black, rounded corners=2pt, align=center, minimum height=3.2em, inner sep=4pt, fill=red!12},
      wt/.style={draw=black!60, align=center, inner sep=3pt, fill=yellow!25, font=\scriptsize},
      ann/.style={font=\scriptsize\itshape},
      arr/.style={-{Stealth[length=2mm]}, semithick},
      hbmarr/.style={arr, red!70!black, dashed},
    ]
    \node[font=\footnotesize\bfseries, anchor=west] at (-0.4, 1.5) {(a) Standard (unfused)};
    \node[data] (xa) at (0.6, 0) {$\mathbf{x},\,\mathbf{g}$\\(HBM)};
    \node[stage] (k1) at (3.5, 0) {scattered gather $+$\\multiply--accumulate};
    \node[hbmbox] (h1) at (6.6, 0) {$\mathbf{u}$\\(HBM)};
    \node[stage] (k2) at (9.5, 0) {\texttt{nn.Linear}\\(cuBLAS/ATen)};
    \node[data] (ya) at (11.9, 0) {$\mathbf{x}'$};
    \draw[arr] (xa) -- (k1);
    \draw[hbmarr] (k1) -- node[above, ann] {write} (h1);
    \draw[hbmarr] (h1) -- node[above, ann] {read} (k2);
    \draw[arr] (k2) -- (ya);
    \node[ann, align=center] at (3.5, -1.1) {thread divergence,\\partial coalescing};
    \node[ann, align=center, red!70!black] at (6.6, -1.1) {extra HBM\\round-trip};
    \node[ann, align=center] at (9.5, -1.1) {13--100\,\%\\occupancy};

    \node[font=\footnotesize\bfseries, anchor=west] at (-0.4, -2.3) {(b) Fused (ours)};
    \node[data] (xb) at (0.6, -4.4) {$\mathbf{x},\,\mathbf{g}$\\(HBM)};
    \node[stage] (g2) at (3.2, -4.4) {gather \&\\concatenate};
    \node[stage] (bg) at (6.1, -4.4) {CUTLASS\\batched GEMM};
    \node[stage] (lg) at (9.2, -4.4) {CUTLASS GEMM\\$+$ bias epilogue};
    \node[data] (yb) at (11.9, -4.4) {$\mathbf{x}'$};
    \node[wt] (wp) at (6.1, -3.15) {$\mathbf{h}$};
    \node[wt] (wl) at (9.2, -3.15) {$\mathbf{W}_{\mathrm{lin}},\,\mathbf{b}_{\mathrm{lin}}$};
    \draw[arr] (xb) -- (g2);
    \draw[arr] (g2) -- node[above, ann] {$\mathbf{z}$} (bg);
    \draw[arr] (bg) -- node[above, ann] {$\mathbf{u}$} (lg);
    \draw[arr] (lg) -- (yb);
    \draw[arr] (wp) -- (bg);
    \draw[arr] (wl) -- (lg);
    \begin{scope}[on background layer]
      \node[draw=green!50!black, dashed, rounded corners=4pt, fill=green!7,
            fit=(g2)(bg)(lg)(wp)(wl), inner sep=6pt] (fusedbox) {};
    \end{scope}
    \node[ann, green!40!black, anchor=north] at (fusedbox.south) {chunked execution, SRAM-staged intermediates, coalesced \texttt{float4} access, $100\,\%$ occupancy};
  \end{tikzpicture}
  \caption{Standard versus fused PointConv $+$ linear pipeline. (a)~The standard implementation gathers and weights neighborhood features in one divergent kernel, materializes the intermediate $\mathbf{u}$ in global memory (HBM), and reads it back for a separately launched cuBLAS/ATen linear layer. (b)~Our design uses an explicit gather-and-concatenate kernel followed by two CUTLASS GEMMs (batched PConv and linear projection with fused bias epilogue), processing points in chunks whose intermediates are staged in on-chip shared memory (SRAM). $\mathbf{z}$ and $\mathbf{u}$ denote the concatenated neighborhood features and the PointConv intermediate defined in Sec.~\ref{sec:forward}.}
  \label{fig:pipeline}
\end{figure}

The standard PointConv implementation executes neighborhood gathering, kernel weighting, and the final linear projection as separate kernels, materializing every intermediate tensor in global memory (Figure~\ref{fig:pipeline}a). Our fused design (Figure~\ref{fig:pipeline}b) consists of three components: (i) a memory-optimized gather-and-concatenate stage, (ii) a CUTLASS batched GEMM that evaluates the PointConv stage and feeds directly into the linear projection GEMM (Section~\ref{sec:forward}), and (iii) an inverse KNN index mapping (Section~\ref{knn_inv_ind}) that enables a two-kernel, atomic-free backward pass (Section~\ref{sec:backward_algorithms}). All arrays carry a leading batch dimension of size $B$. The $B$ point clouds are processed independently, so we omit the batch index throughout.

\subsection{Fused Forward Pass}
\label{sec:forward}

\paragraph{Feature Gathering and Concatenation}  
Our algorithm (Algorithm \ref{alg:pconv_linear_forward}) first uses a memory-optimized gather phase, where we collect the input features $\mathbf{x}(\mathbf{p}_i)$ and the additional features $\mathbf{g}(\mathbf{p}_i - \mathbf{p}_n)$ from the $K$ neighbors of each point and concatenate them along the channel dimension. We launch a CUDA kernel with $B \cdot N_{\mathrm{chunk}} \cdot K \cdot C_{\mathrm{concat}}$ threads to compute, for each  point $\mathbf{p}_i$ and each neighbor $\mathbf{p}_n \in \mathcal{N}(\mathbf{p}_i)$:
\begin{equation}
  \mathbf{z}_{\mathbf{p}_i}(\mathbf{p}_n) = \left[\mathbf{x}(\mathbf{p}_i);\; \mathbf{g}(\mathbf{p}_i - \mathbf{p}_n)\right] \in \mathbb{R}^{C_{\mathrm{concat}}},
  \quad C_{\mathrm{concat}} = C_{\mathrm{in}} + C_{\mathrm{add}}.
\end{equation}

To optimize for memory and compute, we implement two key strategies. First, we achieve coalesced memory access through vectorized \texttt{float4} loads, ensuring 128-byte alignment. Second, for large-scale point clouds with $N_{\mathrm{out}} > 10^4$, we partition the output points into chunks of $N_{\mathrm{chunk}} = 10{,}000$. This batched processing approach limits intermediate memory allocations and maintains consistent GPU occupancy through pipelined kernel launches and workspace reuse.

\paragraph{PConv via Batched GEMM}
We reformulate PointConv as a batched matrix multiplication using CUTLASS, applying the kernel weights $\mathbf{h}(\mathbf{p}_i - \mathbf{p}_n)$ to each neighborhood:
\begin{equation}
  \mathbf{u}_{\mathbf{p}_i} = \sum_{\mathbf{p}_n \in \mathcal{N}(\mathbf{p}_i)} \mathbf{z}_{\mathbf{p}_i}(\mathbf{p}_n)\, \mathbf{h}(\mathbf{p}_i - \mathbf{p}_n)^{\top} = \mathbf{Z}_{\mathbf{p}_i}^{\top} \mathbf{H}_{\mathbf{p}_i}
  \in \mathbb{R}^{C_{\mathrm{concat}} \times C_{\mathrm{mid}}},
\end{equation}
where $\mathbf{Z}_{\mathbf{p}_i} \in \mathbb{R}^{K \times C_{\mathrm{concat}}}$ and $\mathbf{H}_{\mathbf{p}_i} \in \mathbb{R}^{K \times C_{\mathrm{mid}}}$ stack $\mathbf{z}_{\mathbf{p}_i}(\mathbf{p}_n)$ and $\mathbf{h}(\mathbf{p}_i - \mathbf{p}_n)$ over the $K$ neighbors $\mathbf{p}_n \in \mathcal{N}(\mathbf{p}_n)$ as rows, so that $\mathbf{u}_{\mathbf{p}_n}^{\top}$ is the sum inside the parentheses of Eq.~\eqref{eq:pconv_concat}. We flatten $\mathbf{u}_{\mathbf{p}_n}$ to a vector of dimension $T = C_{\mathrm{concat}}\, C_{\mathrm{mid}}$.

Each GEMM is configured with CUTLASS using $64\times64\times8$ threadblocks and $32\times32\times8$ warp tiles. The intermediate results are cached in the 228KB of shared memory (SRAM) per streaming multiprocessor (SM), reducing global memory traffic compared to standard implementation.

\begin{algorithm}[H]
\small
\DontPrintSemicolon
\SetAlgoVlined
\SetKwInOut{Input}{Input}
\SetKwInOut{Output}{Output}
\caption{Fused PConv + Linear Forward Kernel}
\label{alg:pconv_linear_forward}

\Input{
  $\mathbf{x}\in\mathbb{R}^{B\times N\times C_{\mathrm{in}}}$,\\
  $\mathcal{N}\in\mathbb{Z}^{B\times N_{\mathrm{out}}\times K}$,\\
  $\mathbf{h}\in\mathbb{R}^{B\times N_{\mathrm{out}}\times K\times C_{\mathrm{mid}}}$,\\
  $\mathbf{g}\in\mathbb{R}^{B\times N_{\mathrm{out}}\times K\times C_{\mathrm{add}}}$,\\
  $\mathbf{W}_{\mathrm{lin}}\in\mathbb{R}^{C_{\mathrm{out}}\times T}$,\\
  $\mathbf{b}_{\mathrm{lin}}\in\mathbb{R}^{C_{\mathrm{out}}}$
}
\Output{
  $\mathbf{x}'\in\mathbb{R}^{B\times N_{\mathrm{out}}\times C_{\mathrm{out}}}$,\\
  $\mathbf{u}\in\mathbb{R}^{B\times N_{\mathrm{out}}\times T}$
}

\vspace{0.5em}
\tcp{Parameters}
$N_{\mathrm{chunk}}\leftarrow 10^4$;\quad
$C_{\mathrm{concat}}\leftarrow C_{\mathrm{in}}+C_{\mathrm{add}}$;\quad
$\mathbf{x}'\leftarrow 0^{B\times N_{\mathrm{out}}\times C_{\mathrm{out}}}$;\quad
$\mathbf{u}\leftarrow 0^{B\times N_{\mathrm{out}}\times C_{\mathrm{concat}}\,C_{\mathrm{mid}}}$;

\vspace{0.5em}
\If{$N_{\mathrm{out}} > N_{\mathrm{chunk}}$}{
  $\text{num\_chunks}\leftarrow\big\lceil N_{\mathrm{out}}/N_{\mathrm{chunk}}\big\rceil$\;
  \For{$bidx\leftarrow 0$ \KwTo $\text{num\_chunks}-1$}{
    $s\leftarrow bidx\cdot N_{\mathrm{chunk}}$;\quad
    $e\leftarrow \min(s+N_{\mathrm{chunk}},\,N_{\mathrm{out}})$;\quad
    $N_s\leftarrow e - s$\tcp*{chunk $i\in[s,e)$}

    \vspace{0.3em}
    \tcp{Gather via CUDA kernel, $i\in[s,e)$, $\mathbf{p}_n \in \mathcal{N}(\mathbf{p}_i)$}
    \[
      [\mathbf{z}_{\mathbf{p}_i}(\mathbf{p}_n)]_c
      = 
      \begin{cases}
        [\mathbf{x}(\mathbf{p}_i)]_c, & c < C_{\mathrm{in}},\\
        [\mathbf{g}(\mathbf{p}_i - \mathbf{p}_n)]_{c - C_{\mathrm{in}}}, & c \ge C_{\mathrm{in}}
      \end{cases}
    \]

    \vspace{0.3em}
    \tcp{Reshape for PConv GEMM}
    \[
      \mathbf{Z} = \mathrm{view}\bigl(\{\mathbf{Z}_{\mathbf{p}_i}\}_{i=s}^{e-1},[B\,N_s,\,K,\,C_{\mathrm{concat}}]\bigr),
    \]
    \[
      \mathbf{H} = \mathrm{view}\bigl(\{\mathbf{H}_{\mathbf{p}_i}\}_{i=s}^{e-1},[B\,N_s,\,K,\,C_{\mathrm{mid}}]\bigr)
    \]

    \vspace{0.3em}
    \tcp{CUTLASS Batched GEMM for PConv}
    \[
      \mathbf{P} \;=\; \mathrm{CUTLASS\_BatchedGEMM}(\mathbf{Z},\;\mathbf{H})
      \quad\bigl[\;B\,N_s\,\times\,C_{\mathrm{concat}}\;\times\;C_{\mathrm{mid}}\bigr]
    \]
    \[
      \{\mathbf{u}_{\mathbf{p}_i}\}_{i=s}^{e-1}
      \;=\;
      \mathrm{view}\bigl(\mathbf{P},\,[B,\,N_s,\,C_{\mathrm{concat}}\,C_{\mathrm{mid}}]\bigr)
    \]

    \vspace{0.3em}
    \tcp{Linear GEMM + bias}
    \[
      \mathbf{L} = \mathrm{CUTLASS\_GEMM}\bigl(\mathrm{flatten}(\mathbf{P}),\,\mathbf{W}_{\mathrm{lin}}\bigr)
      \quad[\;B\,N_s\,\times\,C_{\mathrm{out}}\bigr]
    \]
    \[
      \mathbf{L} \leftarrow \mathbf{L} + \mathbf{b}_{\mathrm{lin}}
    \]
    \[
      \{\mathbf{x}'_{\mathbf{p}_i}\}_{i=s}^{e-1}
      = 
      \mathrm{view}\bigl(\mathbf{L},\,[B,\,N_s,\,C_{\mathrm{out}}]\bigr)
    \]
  }
}
\Else{
  \vspace{0.3em}
  \tcp{Single-shot full tensor path}
  Launch \texttt{gather\_kernel} to compute $\mathbf{z}\in\mathbb{R}^{B\times N_{\mathrm{out}}\times K\times C_{\mathrm{concat}}}$\;
  
  \vspace{0.3em}
  $\mathbf{Z} = \mathrm{view}\bigl(\mathbf{z},[B\,N_{\mathrm{out}},\,K,\,C_{\mathrm{concat}}]\bigr)$;\quad
  $\mathbf{H} = \mathrm{view}\bigl(\mathbf{h},[B\,N_{\mathrm{out}},\,K,\,C_{\mathrm{mid}}]\bigr)$;

  \vspace{0.3em}
  $\mathbf{P} = \mathrm{CUTLASS\_BatchedGEMM}(\mathbf{Z},\,\mathbf{H})$;\quad
  $\mathbf{u} = \mathrm{view}\bigl(\mathbf{P},[B,\,N_{\mathrm{out}},\,C_{\mathrm{concat}}\,C_{\mathrm{mid}}]\bigr)$;

  \vspace{0.3em}
  $\mathbf{L} = \mathrm{CUTLASS\_GEMM}(\mathrm{flatten}(\mathbf{P}),\,\mathbf{W}_{\mathrm{lin}})$;\;
  $\mathbf{x}' = \mathrm{view}\bigl(\mathbf{L} + \mathbf{b}_{\mathrm{lin}},\,[B,\,N_{\mathrm{out}},\,C_{\mathrm{out}}]\bigr)$;
}

\vspace{0.5em}
\Return{$\mathbf{x}',\;\mathbf{u}$}\;

\end{algorithm}

\paragraph{Linear Layer}  
The final projection applies a fused GEMM with bias addition to the flattened $\mathbf{u}_{\mathbf{p}_i} \in \mathbb{R}^{T}$:
\begin{equation}
  \mathbf{x}'_{\mathbf{p}_i} = \mathbf{W}_{\mathrm{lin}}\, \mathbf{u}_{\mathbf{p}_i} + \mathbf{b}_{\mathrm{lin}} \in \mathbb{R}^{C_{\mathrm{out}}}.
\end{equation}

We fuse the GEMM and bias addition using CUTLASS's epilogue operator to improve L2 cache reuse. We use warp-synchronous tiling, where each warp calculates a $32\times32$ output tile by contracting over a GEMM reduction dimension of 8. With a $64\times64$ threadblock tile, this maps to four warps per block: two along each dimension of the output tile. We also store the linear weights $\mathbf{W}_{\mathrm{lin}}$ in row-major order for optimized memory layout.

\paragraph{Tile mapping on H100}\leavevmode\\
For our benchmark configuration, the PConv stage maps to $400{,}000$ independent $32 \times 16 \times 64$ GEMMs executed in a single \texttt{GemmBatched} launch, while the linear stage is one large $400{,}000 \times 64 \times 512$ GEMM; the H100 (132 SMs) completes these in 505 and 8 scheduling rounds, respectively. Appendix~\ref{app:tile_mapping} gives the detailed tile-mapping analysis.

\subsection{Inverse KNN Index Mapping}
\label{knn_inv_ind}
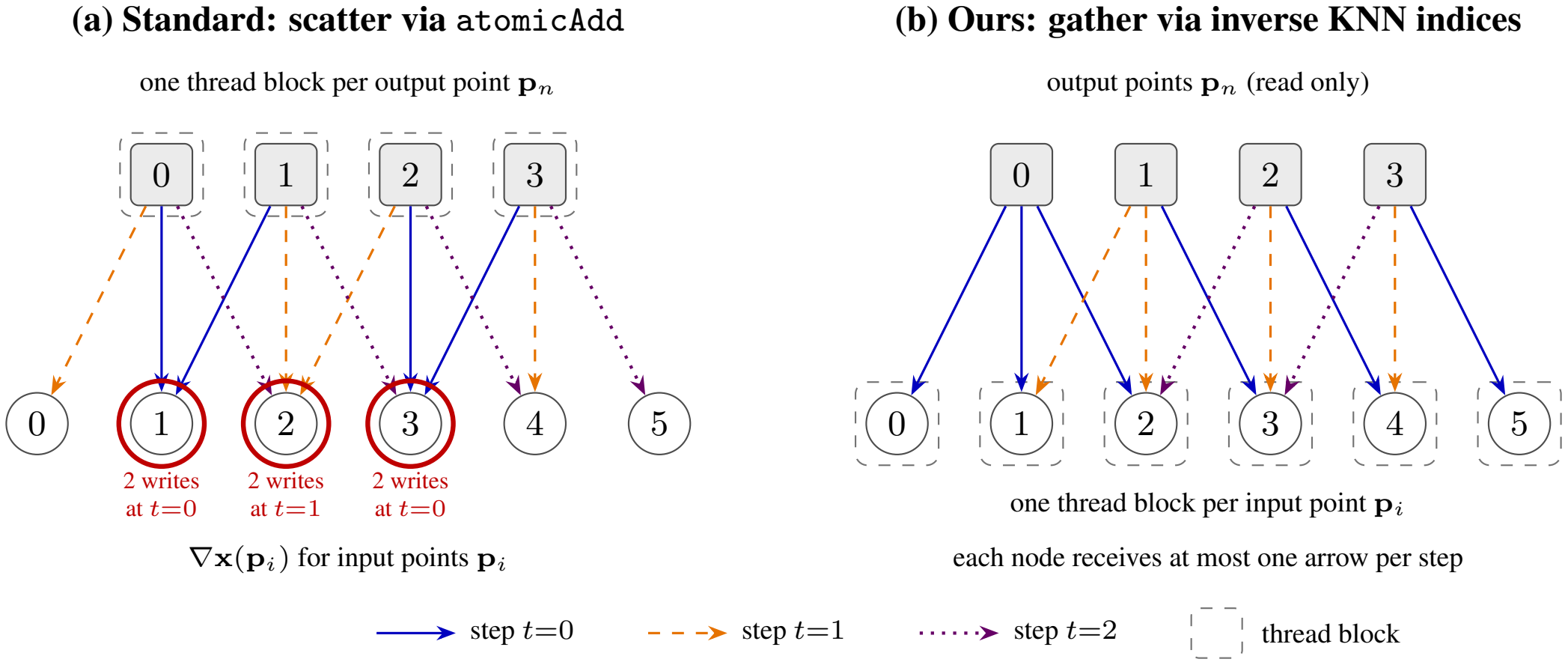
\begin{figure}[t]
  \centering
  \begin{tikzpicture}[
      font=\footnotesize,
      outpt/.style={rectangle, rounded corners=2pt, draw=black!70, fill=black!8, minimum size=1.55em, inner sep=0pt},
      inpt/.style={circle, draw=black!70, fill=white, minimum size=1.55em, inner sep=0pt},
      blk/.style={draw=black!55, dashed, rounded corners=3pt, inner sep=2.5pt},
      lab/.style={font=\scriptsize, align=center},
      t0/.style={-{Stealth[length=1.7mm]}, semithick, blue!75!black},
      t1/.style={-{Stealth[length=1.7mm]}, semithick, orange!90!black, dashed},
      t2/.style={-{Stealth[length=1.7mm]}, thick, violet!80!black, dotted},
      conf/.style={circle, draw=red!75!black, very thick, minimum size=2.15em, inner sep=0pt},
    ]
    \node[font=\footnotesize\bfseries] at (2.75, 3.55) {(a) Standard: scatter via \texttt{atomicAdd}};
    \node[lab] at (2.75, 3.0) {one thread block per output point $\mathbf{p}_n$};
    \foreach \n in {0,...,3} {
      \node[outpt] (a\n) at ({1.1*(\n+1)}, 2.2) {$\n$};
      \node[blk, fit=(a\n)] {};
    }
    \foreach \i in {0,...,5} \node[inpt] (ai\i) at ({1.1*\i}, 0) {$\i$};
    \foreach \n/\i in {0/1, 1/1, 2/3, 3/3} \draw[t0] (a\n) -- (ai\i);
    \foreach \n/\i in {0/0, 1/2, 2/2, 3/4} \draw[t1] (a\n) -- (ai\i);
    \foreach \n/\i in {0/2, 1/3, 2/4, 3/5} \draw[t2] (a\n) -- (ai\i);
    \foreach \i/\t in {1/0, 2/1, 3/0} {
      \node[conf] at (ai\i) {};
      \node[font=\tiny, red!75!black, align=center] at ({1.1*\i}, -0.62) {2 writes\\at $t{=}\t$};
    }
    \node[lab] at (2.75, -1.2) {$\nabla \mathbf{x}(\mathbf{p}_i)$ for input points $\mathbf{p}_i$};
    \begin{scope}[xshift=7.6cm]
      \node[font=\footnotesize\bfseries] at (2.75, 3.55) {(b) Ours: gather via inverse KNN indices};
      \node[lab] at (2.75, 3.0) {output points $\mathbf{p}_n$ (read only)};
      \foreach \n in {0,...,3} \node[outpt] (b\n) at ({1.1*(\n+1)}, 2.2) {$\n$};
      \foreach \i in {0,...,5} {
        \node[inpt] (bi\i) at ({1.1*\i}, 0) {$\i$};
        \node[blk, fit=(bi\i)] {};
      }
      \foreach \n/\i in {0/0, 0/1, 0/2, 1/3, 2/4, 3/5} \draw[t0] (b\n) -- (bi\i);
      \foreach \n/\i in {1/1, 1/2, 2/3, 3/4} \draw[t1] (b\n) -- (bi\i);
      \foreach \n/\i in {2/2, 3/3} \draw[t2] (b\n) -- (bi\i);
      \node[lab] at (2.75, -0.72) {one thread block per input point $\mathbf{p}_i$};
      \node[lab] at (2.75, -1.2) {each node receives at most one arrow per step};
    \end{scope}
    \begin{scope}[yshift=-1.85cm, xshift=3.0cm]
      \draw[t0] (0,0) -- (0.7,0) node[right, black, font=\scriptsize] {step $t{=}0$};
      \draw[t1] (2.4,0) -- (3.1,0) node[right, black, font=\scriptsize] {step $t{=}1$};
      \draw[t2] (4.8,0) -- (5.5,0) node[right, black, font=\scriptsize] {step $t{=}2$};
      \draw[black!55, dashed, rounded corners=2pt] (7.2,-0.22) rectangle (7.65,0.22);
      \node[right, font=\scriptsize] at (7.7,0) {thread block};
    \end{scope}
  \end{tikzpicture}
  \caption{Accumulating the input-feature gradients $\nabla \mathbf{x}(\mathbf{p}_i)$ on a toy example with four output points (squares) and six input points (circles), each output point having $K{=}3$ neighbors. Both panels contain the same twelve neighbor references; arrow color and style give the step at which each contribution is processed, so arrows of one color happen at the same time. (a)~In the standard backward pass, one block per output point processes its $k$-th neighbor at step $t{=}k$. Neighborhoods overlap, so blocks write to the same $\nabla \mathbf{x}(\mathbf{p}_i)$ at the same step (red rings), and \texttt{atomicAdd} serializes these writes. (b)~With the inverse KNN index mapping, one block per input point reads the $t$-th output point of its $\texttt{inv\_neighbors}$ list at step $t$. Each input point receives at most one contribution per step and is written only by its own block, so no atomic operations are needed.}
  \label{fig:atomics}
\end{figure}

\begin{figure}[t]
  \centering
  \begin{tikzpicture}[
      font=\footnotesize,
      cell/.style={draw=black!70, minimum size=0.52cm, inner sep=0pt, font=\footnotesize},
      ncell/.style={cell, fill=blue!10},
      hcell/.style={cell, fill=orange!20},
      pcell/.style={cell, fill=violet!12},
      icell/.style={cell, fill=green!12},
      kcell/.style={cell, fill=black!6},
      idx/.style={font=\tiny, gray},
      steplab/.style={font=\footnotesize\bfseries, anchor=west},
      brc/.style={decorate, decoration={brace, amplitude=3pt}, black!70},
    ]
    \def\cw{0.52}
    \node[steplab] at (0, 0.9) {Input $\mathcal{N}$ \ ($N_{\mathrm{out}}{=}3$, $K{=}2$, $N{=}5$)};
    \foreach \r/\va/\vb in {0/2/4, 1/3/4, 2/1/3} {
      \node[anchor=east, font=\scriptsize] at (1.15, -\r*0.62) {output $\r$:};
      \node[ncell] at (1.55, -\r*0.62) {\va};
      \node[ncell] at (1.55+\cw, -\r*0.62) {\vb};
    }
    \node[steplab] at (6.0, 0.9) {Step 1: histogram \texttt{counts}};
    \foreach [count=\i from 0] \v in {0,1,1,2,2} {
      \node[hcell] at (6.2+\i*\cw, 0.15) {\v};
      \node[idx] at (6.2+\i*\cw, -0.32) {\i};
    }
    \node[steplab] at (6.0, -0.95) {Step 2: running sum $\texttt{inv\_idx}$};
    \foreach [count=\i from 0] \v in {0,0,1,2,4,6} {
      \node[pcell] at (6.2+\i*\cw, -1.7) {\v};
      \node[idx] at (6.2+\i*\cw, -2.17) {\i};
    }
    \node[steplab] at (0, -3.1) {Step 3: fill $\texttt{inv\_neighbors}$ (output point) and $\texttt{inv\_k}$ (neighbor slot)};
    \begin{scope}[yshift=-4.15cm, xshift=2.6cm]
      \node[anchor=east, font=\scriptsize] at (-0.35, 0) {$\texttt{inv\_neighbors}$:};
      \foreach [count=\i from 0] \v in {2,0,1,2,0,1} {
        \node[icell] at (\i*\cw, 0) {\v};
      }
      \node[anchor=east, font=\scriptsize] at (-0.35, -0.62) {$\texttt{inv\_k}$:};
      \foreach [count=\i from 0] \v in {0,0,0,1,1,1} {
        \node[kcell] at (\i*\cw, -0.62) {\v};
        \node[idx] at (\i*\cw, -1.06) {\i};
      }
      \draw[brc] (-0.24, 0.32) -- (0.24, 0.32) node[midway, above=3pt, font=\tiny] {$i{=}1$};
      \draw[brc] (\cw-0.24, 0.32) -- (\cw+0.24, 0.32) node[midway, above=3pt, font=\tiny] {$i{=}2$};
      \draw[brc] (2*\cw-0.24, 0.32) -- (3*\cw+0.24, 0.32) node[midway, above=3pt, font=\tiny] {$i{=}3$};
      \draw[brc] (4*\cw-0.24, 0.32) -- (5*\cw+0.24, 0.32) node[midway, above=3pt, font=\tiny] {$i{=}4$};
    \end{scope}
  \end{tikzpicture}
  \caption{Example of the three-stage inverse KNN index construction (Algorithm~\ref{alg:knn_inverse}) for a toy cloud with $N=5$ input points, $N_{\mathrm{out}}=3$ output points, and $K=2$ neighbors. Step~1 counts how often each input point is referenced. Step~2 computes the running sum $\texttt{inv\_idx}$, where $\texttt{inv\_idx}[i]$ is the total count of input points $0, \dots, i{-}1$, e.g., $\texttt{inv\_idx}[4] = 0 + 1 + 1 + 2 = 4$. Step~3 scatters each reference $(n,k)$ into its point's segment: the entries for input point $i$ occupy positions $[\texttt{inv\_idx}[i], \texttt{inv\_idx}[i{+}1])$, e.g., point 3 is referenced by output 1 (slot $k{=}0$) and output 2 (slot $k{=}1$). $\texttt{inv\_k}$ stores the slot of the input point in the referencing output point's neighbor list: $\texttt{inv\_neighbors}[4] = 0$ and $\texttt{inv\_k}[4] = 1$ because point 4 is the second neighbor (slot $k{=}1$) of output 0, whose neighbors are $(2, 4)$. Input point 0 is never referenced and receives an empty segment.}
  \label{fig:inv_example}
\end{figure}
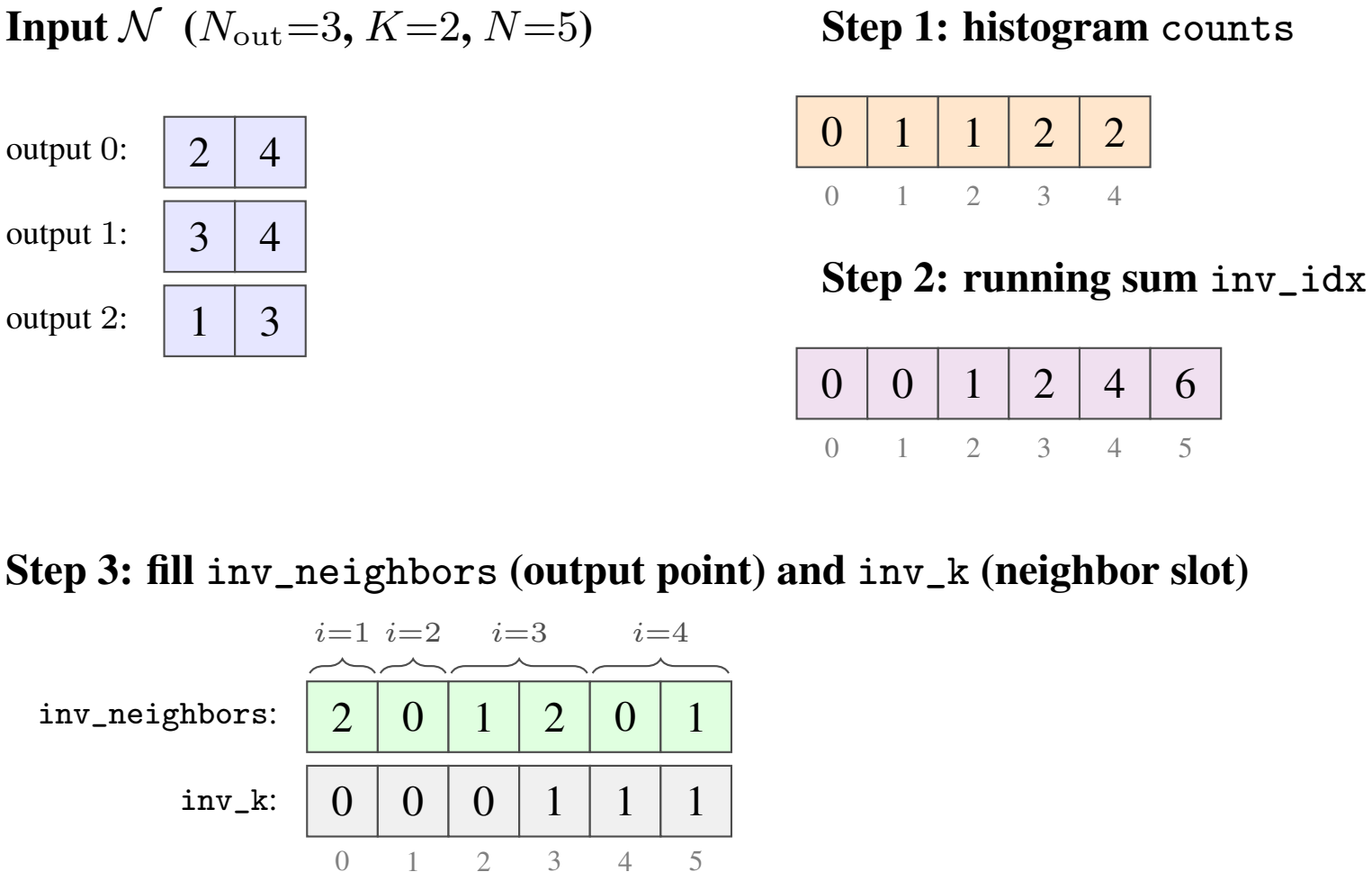

Atomic operations arise in the backward pass when computing the gradient of the input features. An input point \(\mathbf{p}_i\) contributes to every output point whose neighborhood contains it, so its gradient sums over all of them:
\begin{equation}
[\nabla \mathbf{x}(\mathbf{p}_i)]_c = \sum_{\mathbf{p}_n :\, \mathbf{p}_i \in \mathcal{N}(\mathbf{p}_n)} \; \sum_{m=0}^{C_{\mathrm{mid}}-1} [\nabla \mathbf{u}_{\mathbf{p}_n}]_{m\,C_{\mathrm{concat}} + c} \cdot [\mathbf{h}(\mathbf{p}_n - \mathbf{p}_i)]_m.
\end{equation}
The neighbor indices \(\mathcal{N} \in \mathbb{Z}^{B \times N_{\mathrm{out}} \times K}\) are stored per output point, so the standard implementation assigns one thread block to each output point \(\mathbf{p}_n\). The block computes the contribution of \(\mathbf{p}_n\) for each of its \(K\) neighbors and adds it to \(\nabla \mathbf{x}(\mathbf{p}_i)\) with \texttt{atomicAdd} (Figure~\ref{fig:atomics}a). Each input point appears in \(N_{\mathrm{out}} K / N\) neighborhoods on average, 64 in our benchmark configuration, so many blocks update the same address concurrently and the hardware serializes these updates. To instead assign one block to each input point and let it gather all contributions with a single write (Figure~\ref{fig:atomics}b), the block must know which output points have \(\mathbf{p}_i\) as a neighbor and at which neighbor slot \(k\). This is the inverse of the neighbor lists, and we construct it with a three-stage CUDA pipeline (Algorithm \ref{alg:knn_inverse}). Figure~\ref{fig:inv_example} illustrates the construction on a toy example.
In the first stage, a histogram is built by counting how many times each input point is referenced as a neighbor. To support large point clouds, the counting is performed in segments of \(N\), each launched as a separate CUDA grid along the \(y\)-dimension. In the second stage, we compute a running sum over the histogram, \(\texttt{inv\_idx} \in \mathbb{Z}^{B \times (N + 1)}\), where \(\texttt{inv\_idx}[i]\) is the total number of references to input points \(0, \dots, i-1\). Laying the reference lists of all input points end to end in one flat buffer, the list for input point \(i\) therefore starts at position \(\texttt{inv\_idx}[i]\) and ends before \(\texttt{inv\_idx}[i+1]\). In the final stage, we use this index and a thread-safe counter to populate \(\texttt{inv\_neighbors} \in \mathbb{Z}^{B \times N_{\mathrm{out}}K}\) with the IDs of output points referencing each input point and \(\texttt{inv\_k} \in \mathbb{Z}^{B \times N_{\mathrm{out}}K}\) with the corresponding neighbor slot: if \(\texttt{inv\_neighbors}[j] = n\) for an entry \(j\) in the list of input point \(\mathbf{p}_i\), then \(\texttt{inv\_k}[j] = k\) means that \(\mathbf{p}_i\) is the \(k\)-th neighbor in \(\mathcal{N}(\mathbf{p}_n)\). The backward pass needs this slot because \(\mathbf{h}(\mathbf{p}_n - \mathbf{p}_i)\) and \(\mathbf{g}(\mathbf{p}_n - \mathbf{p}_i)\) are stored per output point and slot.
This construction is critical for the input-only backward kernel (Algorithm \ref{alg:input_only_backward}), as it provides fast and conflict-free accumulation of gradients for points that were not part of the forward pass but contributed to output as neighbors.

\vspace{1em}
\begin{algorithm}[H]
\small
\DontPrintSemicolon
\SetAlgoLined
\SetKwInOut{Input}{Input}
\SetKwInOut{Output}{Output}
\caption{Inverse KNN Index Construction Kernel}
\label{alg:knn_inverse}
\Input{
  $\mathcal{N} \in \mathbb{Z}^{B \times N_{\mathrm{out}} \times K}$: KNN indices per output point,\\
  $N$: total number of input points.
}
\Output{
  $\texttt{inv\_neighbors} \in \mathbb{Z}^{B \times N_{\mathrm{out}}K}$: All output points referencing each input point,\\
  $\texttt{inv\_k} \in \mathbb{Z}^{B \times N_{\mathrm{out}}K}$: Corresponding neighbor indices \(k \in [0, K)\),\\
  $\texttt{inv\_idx} \in \mathbb{Z}^{B \times (N + 1)}$: Running sum of counts per input point.
}

\vspace{0.5em}
\ForEach{point cloud in the batch}{
    Initialize $\texttt{counts} \in \mathbb{Z}^{N}$ with zeros\;

    \tcp*[h]{Step 1: Count how many times each input point is referenced as a neighbor}\\
    \ForEach{point segment $[s, s+\delta)$ covering $N_{\mathrm{out}}$}{
        \ForEach{$n \in [s, s+\delta)$ \textbf{and} $k \in [0, K)$ (in parallel)}{
            $i \leftarrow$ index of the $k$-th point of $\mathcal{N}(\mathbf{p}_n)$\;
            \If{$0 \le i < N$}{
                \texttt{atomicAdd} to $\texttt{counts}[i]$ by 1\;
            }
        }
    }

    \tcp*[h]{Step 2: Running sum of counts per input point}\\
    \texttt{inv\_idx}[0] $\leftarrow 0$\;
    \For{$i \leftarrow 0$ \KwTo $N-1$}{
        $\texttt{inv\_idx}[i+1] \leftarrow \texttt{inv\_idx}[i] + \texttt{counts}[i]$\;
    }

    Reset $\texttt{counts} \leftarrow 0$\;

    \tcp*[h]{Step 3: Fill inverse neighbor and k-index buffers}\\
    \ForEach{point segment $[s, s+\delta)$ covering $N_{\mathrm{out}}$}{
        \ForEach{$n \in [s, s+\delta)$ \textbf{and} $k \in [0, K)$ (in parallel)}{
            $i \leftarrow$ index of the $k$-th point of $\mathcal{N}(\mathbf{p}_n)$\;
            \If{$0 \le i < N$}{
                $pos \leftarrow \texttt{atomicAdd}(\texttt{counts}[i], 1)$\;
                $j \leftarrow \texttt{inv\_idx}[i] + pos$\;
                $\texttt{inv\_neighbors}[j] \leftarrow n$,\quad
                $\texttt{inv\_k}[j] \leftarrow k$\;
            }
        }
    }
}
\end{algorithm}

\subsection{Backward Pass}
\label{sec:backward_algorithms}
The fused backward pass (Algorithm~\ref{alg:fused_backward}) is implemented using two specialized CUDA kernels. We write $\nabla q$ for the gradient of the loss with respect to a quantity $q$. The first, the \textit{output-point kernel}, computes gradients for all output points \(\mathbf{p}_n\) that were explicitly processed during the forward pass (\(n < N_{\mathrm{out}}\)). This includes gradients with respect to the linear bias \(\nabla \mathbf{b}_{\mathrm{lin}}\) and weights \(\nabla \mathbf{W}_{\mathrm{lin}}\), the intermediate pointconv output gradient \(\nabla \mathbf{u}_{\mathbf{p}_n} = \mathbf{W}_{\mathrm{lin}}^{\top}\, \nabla \mathbf{x}'_{\mathbf{p}_n}\), and the gradients required for the PointConv stage: \(\nabla \mathbf{h}, \nabla \mathbf{g}, \nabla \mathbf{x}\). The second, the \textit{input-only kernel}, processes input points \(\mathbf{p}_i\) (\(i \ge N_{\mathrm{out}}\)) that were not directly involved in the forward pass but were referenced as neighbors. It updates \(\nabla \mathbf{x}\) using the inverse KNN index mapping constructed during preprocessing. Figure~\ref{fig:atomics} contrasts the atomic scatter of the standard backward pass with our inverse-index gather.
Recall that \(T = C_{\mathrm{concat}} \, C_{\mathrm{mid}}\) denotes the dimensionality of the flattened PConv feature per point.

\begin{algorithm}[H]
\scriptsize
\DontPrintSemicolon
\SetAlgoLined
\SetKwInOut{Input}{Input}
\SetKwInOut{Output}{Output}
\caption{Fused PConv + Linear Backward Kernel}
\label{alg:fused_backward}

\Input{
  $\nabla \mathbf{x}'\in\mathbb{R}^{B\times N_{\mathrm{out}}\times C_{\mathrm{out}}}$,\quad
  $\mathbf{x}\in\mathbb{R}^{B\times N\times C_{\mathrm{in}}}$,\\
  $\mathcal{N}\in\mathbb{Z}^{B\times N_{\mathrm{out}}\times K}$,\quad
  $\mathbf{g}\in\mathbb{R}^{B\times N_{\mathrm{out}}\times K\times C_{\mathrm{add}}}$,\\
  $\mathbf{h}\in\mathbb{R}^{B\times N_{\mathrm{out}}\times K\times C_{\mathrm{mid}}}$,\quad
  $\mathbf{W}_{\mathrm{lin}}\in\mathbb{R}^{C_{\mathrm{out}}\times T}$,\quad
  $\mathbf{u}\in\mathbb{R}^{B\times N_{\mathrm{out}}\times T}$
}

\Output{
  $\nabla \mathbf{x}\in\mathbb{R}^{B\times N\times C_{\mathrm{in}}}$,\quad
  $\nabla \mathbf{h} \in \mathbb{R}^{B\times N_{\mathrm{out}}\times K\times C_{\mathrm{mid}}}$,\\
  $\nabla \mathbf{g} \in \mathbb{R}^{B\times N_{\mathrm{out}}\times K\times C_{\mathrm{add}}}$,\quad
  $\nabla \mathbf{W}_{\mathrm{lin}}\in\mathbb{R}^{C_{\mathrm{out}}\times T}$,\quad
  $\nabla \mathbf{b}_{\mathrm{lin}}\in\mathbb{R}^{C_{\mathrm{out}}}$
}

\vspace{0.5em}
\tcp{Thread setup: one block per output point $\mathbf{p}_n$ of point cloud $batch$}
$tid \leftarrow \texttt{threadIdx.x}$;\quad
$iter \leftarrow \texttt{blockIdx.x}$;\quad
$batch \leftarrow \lfloor iter / N_{\mathrm{out}} \rfloor$;\quad
$n \leftarrow iter \bmod N_{\mathrm{out}}$;

\vspace{0.5em}
\If{$batch \ge B$}{\Return}

\vspace{0.5em}
\tcp{1. Compute bias gradient}
\For{$o \leftarrow tid$ \KwTo $C_{\mathrm{out}}-1$ \KwBy blockDim.x}{
  $\texttt{atomicAdd}\bigl([\nabla \mathbf{b}_{\mathrm{lin}}]_o,\; [\nabla \mathbf{x}'_{\mathbf{p}_n}]_o\bigr)$\;

}

\vspace{0.5em}
\tcp{2. Compute intermediate gradient $\nabla \mathbf{u}_{\mathbf{p}_n}$ in shared memory}
\For{$t \leftarrow tid$ \KwTo $T-1$ \KwBy blockDim.x}{
      $[\nabla \mathbf{u}_{\mathbf{p}_n}]_t \leftarrow \sum_{o=0}^{C_{\mathrm{out}}-1} [\nabla \mathbf{x}'_{\mathbf{p}_n}]_o \cdot [\mathbf{W}_{\mathrm{lin}}]_{o,t}$\;
}
\texttt{syncthreads}

\vspace{0.5em}
\tcp{3. PConv weight gradients}
\For{$idx \leftarrow tid$ \KwTo $K \cdot C_{\mathrm{mid}} - 1$ \KwBy blockDim.x}{
  $k \leftarrow idx \bmod K$,\quad $m \leftarrow \lfloor idx / K \rfloor$;\;
  $wg \leftarrow 0$;\;
  $\mathbf{p}_i \leftarrow$ $k$-th point of $\mathcal{N}(\mathbf{p}_n)$;\;
  \If{$0 \le i < N$}{
    \For{$c \leftarrow 0$ \KwTo $C_{\mathrm{in}}-1$}{
      $wg \mathrel{+}= [\nabla \mathbf{u}_{\mathbf{p}_n}]_{m\,C_{\mathrm{concat}}+c} \cdot [\mathbf{x}(\mathbf{p}_i)]_c$\;
    }
  }
  \For{$a \leftarrow 0$ \KwTo $C_{\mathrm{add}}-1$}{
    $wg \mathrel{+}= [\nabla \mathbf{u}_{\mathbf{p}_n}]_{m\,C_{\mathrm{concat}}+C_{\mathrm{in}}+a} \cdot [\mathbf{g}(\mathbf{p}_n - \mathbf{p}_i)]_a$\;
  }
  $[\nabla \mathbf{h}(\mathbf{p}_i - \mathbf{p}_n)]_m \leftarrow wg$;
}

\vspace{0.5em}
\tcp{4. Additional feature gradients}
\For{$idx \leftarrow tid$ \KwTo $K \cdot C_{\mathrm{add}} - 1$ \KwBy blockDim.x}{
  $k \leftarrow idx \bmod K$,\quad $a \leftarrow \lfloor idx / K \rfloor$;\;
  $ag \leftarrow 0$;\;
  \For{$m \leftarrow 0$ \KwTo $C_{\mathrm{mid}}-1$}{
    $ag \mathrel{+}= [\nabla \mathbf{u}_{\mathbf{p}_n}]_{m\,C_{\mathrm{concat}}+C_{\mathrm{in}}+a} \cdot [\mathbf{h}(\mathbf{p}_n - \mathbf{p}_i)]_m$\;
  }
  $[\nabla \mathbf{g}(\mathbf{p}_i - \mathbf{p}_n)]_a \leftarrow ag$;
}

\vspace{0.5em}
\tcp{5. Input feature gradients}
\For{$k \leftarrow 0$ \KwTo $K-1$}{
    $\mathbf{p}_i \leftarrow$ $k$-th point of $\mathcal{N}(\mathbf{p}_n)$;\\
    \If{$0 \le i < N$}{
        \For{$c \leftarrow tid$ \KwTo $C_{\mathrm{in}}-1$ \KwBy blockDim.x}{
            $ig \leftarrow 0$;\;
            \For{$m \leftarrow 0$ \KwTo $C_{\mathrm{mid}}-1$}{
                $ig \mathrel{+}= [\nabla \mathbf{u}_{\mathbf{p}_n}]_{m\,C_{\mathrm{concat}}+c} \cdot [\mathbf{h}(\mathbf{p}_n - \mathbf{p}_i)]_m$\;
            }
            $\texttt{atomicAdd}\bigl([\nabla \mathbf{x}(\mathbf{p}_i)]_c,\; ig\bigr)$\;
        }
    }
}

\vspace{0.5em}
\tcp{6. Linear weight gradients}
$chunk \leftarrow \lceil T / \texttt{blockDim.x} \rceil$;\quad
$start \leftarrow tid \cdot chunk$;\quad
$end \leftarrow \min(start + chunk, T)$;

\For{$o \leftarrow 0$ \KwTo $C_{\mathrm{out}}-1$}{
  \For{$t \leftarrow start$ \KwTo $end - 1$}{
    $\texttt{atomicAdd}\bigl([\nabla \mathbf{W}_{\mathrm{lin}}]_{o,t},\; [\nabla \mathbf{x}'_{\mathbf{p}_n}]_o \cdot [\mathbf{u}_{\mathbf{p}_n}]_t\bigr)$\;
  }
}
\end{algorithm}

\begin{algorithm}[H]
\DontPrintSemicolon
\SetAlgoLined
\SetKwInOut{Input}{Input}
\SetKwInOut{Output}{Output}
\caption{Input-Only Backward Kernel}
\label{alg:input_only_backward}

\Input{
  $\nabla \mathbf{x}'\in\mathbb{R}^{B\times N_{\mathrm{out}}\times C_{\mathrm{out}}}$,\quad
  $\mathbf{x}\in\mathbb{R}^{B\times N\times C_{\mathrm{in}}}$,\\
  $\texttt{inv\_idx}\in\mathbb{Z}^{B\times (N+1)}$,\quad
  $\texttt{inv\_neighbors}\in\mathbb{Z}^{B\times N_{\mathrm{out}}K}$,\quad
  $\texttt{inv\_k}\in\mathbb{Z}^{B\times N_{\mathrm{out}}K}$,\\
  $\mathbf{h}\in\mathbb{R}^{B\times N_{\mathrm{out}}\times K\times C_{\mathrm{mid}}}$,\quad
  $\mathbf{W}_{\mathrm{lin}}\in\mathbb{R}^{C_{\mathrm{out}}\times T}$
}

\Output{
  $\nabla \mathbf{x}\in\mathbb{R}^{B\times N\times C_{\mathrm{in}}}$
}

\vspace{0.5em}
\tcp{Thread setup: one block per input-only point $\mathbf{p}_i$}
$tid \leftarrow \texttt{threadIdx.x}$;\quad
$iter \leftarrow \texttt{blockIdx.x}$;\quad
$batch \leftarrow \lfloor iter / (N - N_{\mathrm{out}}) \rfloor$;\quad
$i \leftarrow N_{\mathrm{out}} + (iter \bmod (N - N_{\mathrm{out}}))$;

\vspace{0.5em}
\If{$i \ge N$}{\Return}

\vspace{0.5em}
\tcp{Inverse neighbor range lookup}
$\ell \leftarrow \texttt{inv\_idx}[i]$;\quad
\If{$\ell = -1$}{\Return}

\vspace{0.5em}
Find next index $r$ such that $\texttt{inv\_idx}[\cdot] \neq -1$ for $i+1 \leq \cdot < N$\;
\If{none found}{set $r \leftarrow N_{\mathrm{out}}K$}

\vspace{0.5em}
\tcp{Accumulate gradients from referencing output points}
\For{$c \leftarrow tid$ \KwTo $C_{\mathrm{in}}-1$ \KwBy blockDim.x}{
  $sum \leftarrow 0$;

  \For{$j \leftarrow \ell$ \KwTo $r - 1$}{
    $n \leftarrow \texttt{inv\_neighbors}[j]$;\quad
    $k \leftarrow \texttt{inv\_k}[j]$\tcp*{slot of $\mathbf{p}_i$ in $\mathcal{N}(\mathbf{p}_n)$}

    \For{$m \leftarrow 0$ \KwTo $C_{\mathrm{mid}}-1$}{
      $t \leftarrow m\,C_{\mathrm{concat}} + c$;

      $[\nabla \mathbf{u}_{\mathbf{p}_n}]_t \leftarrow \sum_{o=0}^{C_{\mathrm{out}}-1} [\nabla \mathbf{x}'_{\mathbf{p}_n}]_o \cdot [\mathbf{W}_{\mathrm{lin}}]_{o,t}$;

      $sum \mathrel{+}= [\nabla \mathbf{u}_{\mathbf{p}_n}]_t \cdot [\mathbf{h}(\mathbf{p}_n - \mathbf{p}_i)]_m$;
    }
  }

  $[\nabla \mathbf{x}(\mathbf{p}_i)]_c \leftarrow sum$;
}
\end{algorithm}

\subsubsection{Fused Backward Kernel}

To compute gradients for the fused PointConv + Linear layer, we launch a single CUDA block per output point \(\mathbf{p}_n\) of each point cloud, creating a total of \(B \times N_{\mathrm{out}}\) blocks. Each block processes one output point by determining its batch index and point index, with threads computing gradients using shared memory. A key optimization is that the intermediate gradient \(\nabla \mathbf{u}_{\mathbf{p}_n} \in \mathbb{R}^{T}\) is kept in a shared-memory buffer for reuse across gradient computations. First, each thread updates the bias gradient using:
\[
[\nabla \mathbf{b}_{\mathrm{lin}}]_o \mathrel{+}= [\nabla \mathbf{x}'_{\mathbf{p}_n}]_o
\]
Then, all threads compute the intermediate gradient as:
\begin{equation}
[\nabla \mathbf{u}_{\mathbf{p}_n}]_t = \sum_{o=0}^{C_{\mathrm{out}}-1} [\nabla \mathbf{x}'_{\mathbf{p}_n}]_o \cdot [\mathbf{W}_{\mathrm{lin}}]_{o,t}, \quad \text{for } t \in [0, T).
\end{equation}
This shared buffer allows subsequent computations to avoid recomputing or reloading values from global memory.

The PointConv weight gradients are then computed using this shared gradient as:
\begin{align*}
[\nabla \mathbf{h}(\mathbf{p}_n - \mathbf{p}_i)]_m &=
\sum_{c=0}^{C_{\mathrm{in}}-1}
[\nabla \mathbf{u}_{\mathbf{p}_n}]_{m\,C_{\mathrm{concat}} + c}
\cdot [\mathbf{x}(\mathbf{p}_i)]_c \\
&\quad + \sum_{a=0}^{C_{\mathrm{add}}-1}
[\nabla \mathbf{u}_{\mathbf{p}_n}]_{m\,C_{\mathrm{concat}} + C_{\mathrm{in}} + a}
\cdot [\mathbf{g}(\mathbf{p}_n - \mathbf{p}_i)]_a
\end{align*}
for each neighbor \(\mathbf{p}_i \in \mathcal{N}(\mathbf{p}_n)\) and each mid-channel \(m\). Similarly, the gradients with respect to the additional features are computed as:
\[
[\nabla \mathbf{g}(\mathbf{p}_n - \mathbf{p}_i)]_a = \sum_{m=0}^{C_{\mathrm{mid}}-1} [\nabla \mathbf{u}_{\mathbf{p}_n}]_{m\,C_{\mathrm{concat}} + C_{\mathrm{in}} + a} \cdot [\mathbf{h}(\mathbf{p}_n - \mathbf{p}_i)]_m
\]
for each neighbor \(\mathbf{p}_i\) and each additional channel \(a\). For each neighbor \(\mathbf{p}_i \in \mathcal{N}(\mathbf{p}_n)\), the input gradients are accumulated using:
\begin{equation}
[\nabla \mathbf{x}(\mathbf{p}_i)]_c \mathrel{+}= \sum_{m=0}^{C_{\mathrm{mid}} - 1} [\nabla \mathbf{u}_{\mathbf{p}_n}]_{m\,C_{\mathrm{concat}} + c} \cdot [\mathbf{h}(\mathbf{p}_n - \mathbf{p}_i)]_m
\end{equation}
with atomic additions to ensure correctness when neighbors are shared. Finally, the linear weight gradients are computed by assigning a chunk of the output-channel and input-dimension pairs \((o, t)\) to each thread and performing:
\[
[\nabla \mathbf{W}_{\mathrm{lin}}]_{o,t} \mathrel{+}= [\nabla \mathbf{x}'_{\mathbf{p}_n}]_o \cdot [\mathbf{u}_{\mathbf{p}_n}]_t
\]
across the relevant output and feature channels. This fused implementation removes all intermediate memory barriers between PointConv and Linear layers and maximizes data reuse within a single kernel invocation.

\vspace{1em}
\subsubsection{Input-Only Backward Kernel}

The second kernel handles input points \(\mathbf{p}_i\) with \(i \in [N_{\mathrm{out}}, N)\) that are not processed during the forward pass but appear as neighbors in PointConv operations. Although input-only points are not directly processed in the forward pass, they receive gradients because they contribute to the outputs as neighbors and thus influence the loss. To avoid atomic operations and ensure conflict-free memory writes, we launch a single CUDA block per such input-only point. Using the precomputed inverse neighbor indices \(\texttt{inv\_idx}\), each block determines the start \(\ell = \texttt{inv\_idx}[i]\) and the end \(r = \min \{ \texttt{inv\_idx}[i'] \,|\, i' > i \text{ and } \texttt{inv\_idx}[i'] \ne -1 \}\) of the references, defaulting to \(r = N_{\mathrm{out}}K\) if no such \(i'\) exists.

Each thread within the block iterates over the channel dimension and accumulates the gradient for its input channel index \(c\). For each output point \(\mathbf{p}_n\) whose neighborhood contains \(\mathbf{p}_i\), stored at positions \([\ell, r)\), and for every mid-channel \(m\), the intermediate gradient from the linear layer is computed as:
\[
[\nabla \mathbf{u}_{\mathbf{p}_n}]_t = \sum_{o=0}^{C_{\mathrm{out}} - 1} [\nabla \mathbf{x}'_{\mathbf{p}_n}]_o \cdot [\mathbf{W}_{\mathrm{lin}}]_{o,t}
\]
where \(t = m\,C_{\mathrm{concat}} + c\). This is followed by:
\[
[\nabla \mathbf{x}(\mathbf{p}_i)]_c \mathrel{+}= [\nabla \mathbf{u}_{\mathbf{p}_n}]_t \cdot [\mathbf{h}(\mathbf{p}_n - \mathbf{p}_i)]_m
\]
The use of a one-block-per-point policy guarantees exclusive access to each \(\nabla \mathbf{x}(\mathbf{p}_i)\) location, eliminating the need for atomic operations and allowing fast, branch-free accumulation. This two-kernel backward approach achieves a $1.6\times$ end-to-end speedup ($1.8\times$ at the kernel level) over the standard stage-by-stage backward implementation (Sec.~\ref{emp_val_pointconv}).

\section{Performance Analysis}
\label{emp_val}

We analyze the DRAM traffic and compute throughput of the standard unfused and our fused PointConv + Linear implementations on the H100 GPU using the following parameters:

\begin{itemize}
  \item Batch size $B = 1$
  \item Number of points $N = N_{\mathrm{out}} = 400{,}000$ (every input point is also an output point in this configuration)
  \item Neighborhood size $K = 64$
  \item Input channels $C_{\mathrm{in}} = 16$, Additional channels $C_{\mathrm{add}} = 16$
  \item Mid channels $C_{\mathrm{mid}} = 16$, Output channels $C_{\mathrm{out}} = 64$
  \item Data type: \texttt{float32} (4 bytes)
\end{itemize}

Throughout this section we use a first-order traffic model: every tensor is counted exactly once per producing or consuming stage, assuming perfect coalescing and caching. The model therefore gives a lower bound on actual DRAM traffic; it ignores staging traffic for intermediates within a stage and re-reads caused by imperfect access patterns.

\subsection{Theoretical DRAM Traffic}
\label{sec:dram_traffic}

Table~\ref{tab:dram_traffic} accounts for all reads and writes to global memory in the forward and backward passes of both implementations; the per-tensor derivations are given in Appendix~\ref{app:dram_traffic}.

\begin{table}[t]
  \caption{First-order DRAM traffic per tensor (MB, \texttt{float32}) for the benchmark configuration. The forward pass is identical for both implementations because the fused kernel must still materialize $\mathbf{u}$ for the backward pass. In the backward pass, fusion keeps $\nabla \mathbf{u}$ in shared memory, eliminating its $819.2$~MB write and $819.2$~MB re-read at the cost of reading the inverse-index arrays ($206.4$~MB).}
  \label{tab:dram_traffic}
  \centering
  \small
  \begin{tabular}{lrrr}
    \toprule
    & Forward & \multicolumn{2}{c}{Backward} \\
    \cmidrule(lr){3-4}
    Tensor & (both) & Standard & Fused (ours) \\
    \midrule
    \multicolumn{4}{l}{\textit{Reads}} \\
    $\mathbf{x}$                                        & 25.6   & 25.6   & 25.6 \\
    $\mathbf{g}$                           & 1638.4 & 1638.4 & 1638.4 \\
    $\mathbf{h}$                         & 1638.4 & 1638.4 & 1638.4 \\
    $\mathcal{N}$                             & 102.4  & 102.4  & 102.4 \\
    $\mathbf{W}_{\mathrm{lin}}$, $\mathbf{b}_{\mathrm{lin}}$     & 0.1    & 0.1    & 0.1 \\
    $\nabla \mathbf{x}'$                                 & --     & 102.4  & 102.4 \\
    $\mathbf{u}$                         & --     & 819.2  & 819.2 \\
    $\nabla \mathbf{u}$                  & --     & 819.2  & -- \\
    $\texttt{inv\_neighbors}$, $\texttt{inv\_k}$ & --   & --     & 204.8 \\
    $\texttt{inv\_idx}$                        & --     & --     & 1.6 \\
    \midrule
    \multicolumn{4}{l}{\textit{Writes}} \\
    $\mathbf{u}$                         & 819.2  & --     & -- \\
    $\mathbf{x}'$                                       & 102.4  & --     & -- \\
    $\nabla \mathbf{u}$                  & --     & 819.2  & -- \\
    $\nabla \mathbf{x}$                                 & --     & 25.6   & 25.6 \\
    $\nabla \mathbf{h}$                  & --     & 1638.4 & 1638.4 \\
    $\nabla \mathbf{g}$                    & --     & 1638.4 & 1638.4 \\
    $\nabla \mathbf{W}_{\mathrm{lin}}$, $\nabla \mathbf{b}_{\mathrm{lin}}$ & --     & 0.1    & 0.1 \\
    \midrule
    Total (MB)                                 & 4326.5 & 9267.5 & 7835.5 \\
    Total (GB)                                 & 4.33   & 9.27   & 7.84 \\
    \bottomrule
  \end{tabular}
\end{table}

\paragraph{Forward pass}\leavevmode\\
Under this model, the forward traffic of the two implementations is identical ($4.33$~GB): the dominant terms are the neighborhood-replicated tensors $\mathbf{g}$ and $\mathbf{h}$ ($1638.4$~MB each), which both implementations must read, and the intermediate $\mathbf{u}$, which the fused kernel must also write out because the backward pass consumes it. The forward speedup of the fused design therefore does not come from reduced tensor traffic; it comes from eliminating divergent scatter-gather access inside the compute kernel, replacing the pointwise multiply-accumulate with CUTLASS GEMMs, and removing the separate cuBLAS/ATen launch pipeline of the linear layer, which together raise achieved occupancy from 25-100\,\% to a consistent 100\,\% (Table~\ref{tab:kernel_metrics}).

\paragraph{Backward pass}\leavevmode\\
The standard backward pass round-trips the intermediate gradient $\nabla \mathbf{u}$ through global memory: the linear-layer backward writes it ($819.2$~MB) and the PointConv backward immediately reads it back ($819.2$~MB). Our fused backward kernel computes this gradient in shared memory (Sec.~\ref{sec:backward_algorithms}) and consumes it in place, eliminating both transfers. The inverse-index arrays add only $206.4$~MB of reads in exchange. In total, the fused backward pass moves $7.84$~GB versus $9.27$~GB for the standard implementation, a $15\,\%$ reduction in DRAM traffic.

\subsection{Theoretical FLOPs}
\label{std_th_flops}

The FLOP count is identical for both implementations. Each element of the intermediate $\mathbf{u}$ (of shape $[B, N_{\mathrm{out}}, T]$) is computed as
\[
[\mathbf{u}_{\mathbf{p}_i}]_{c \cdot C_{\mathrm{mid}} + m} = \sum_{\mathbf{p}_n \in \mathcal{N}(\mathbf{p}_i)} [\mathbf{z}_{\mathbf{p}_i}(\mathbf{p}_n)]_c \cdot [\mathbf{h}(\mathbf{p}_i - \mathbf{p}_n)]_m,
\]
i.e., $K$ multiply-add operations for each of the $C_{\mathrm{mid}} \cdot C_{\mathrm{concat}}$ output channels, giving $2 \cdot N_{\mathrm{out}} \cdot K \cdot C_{\mathrm{mid}}\, C_{\mathrm{concat}} = 26.2$~GFLOPs. The linear layer is a matrix multiplication $[N_{\mathrm{out}} \times 512] \times [512 \times 64]$, contributing another $2 \cdot N_{\mathrm{out}} \cdot 512 \cdot 64 = 26.2$~GFLOPs. The forward pass thus totals $52.4$~GFLOPs; we approximate the backward pass at twice the forward cost, $104.8$~GFLOPs.

\subsection{Operational Intensity and Performance Characterization}
\label{sec:operational_intensity}
\label{operational_intensity}

To determine whether the PointConv + Linear operation is memory-bound or compute-bound, we compare its \textbf{operational intensity} (OI), the ratio of floating-point operations to DRAM traffic, against the H100's \textbf{machine balance point}:
\[
\text{OI} = \frac{\text{Total FLOPs}}{\text{Total DRAM Traffic (Bytes)}},
\qquad
\text{Balance}_{\text{H100}} = \frac{67 \times 10^{12}\ \text{FLOPs/s}}{3.35 \times 10^{12}\ \text{B/s}} \approx 20.0\ \text{FLOPs/byte}.
\]
Combining the traffic totals of Table~\ref{tab:dram_traffic} with the FLOP counts above yields
\[
\text{OI}_{\text{fwd}} = \frac{52.4}{4.33} \approx 12.1\ \text{(both)},
\qquad
\text{OI}_{\text{bwd}}^{\text{std}} = \frac{104.8}{9.27} \approx 11.3,
\qquad
\text{OI}_{\text{bwd}}^{\text{fused}} = \frac{104.8}{7.84} \approx 13.4.
\]

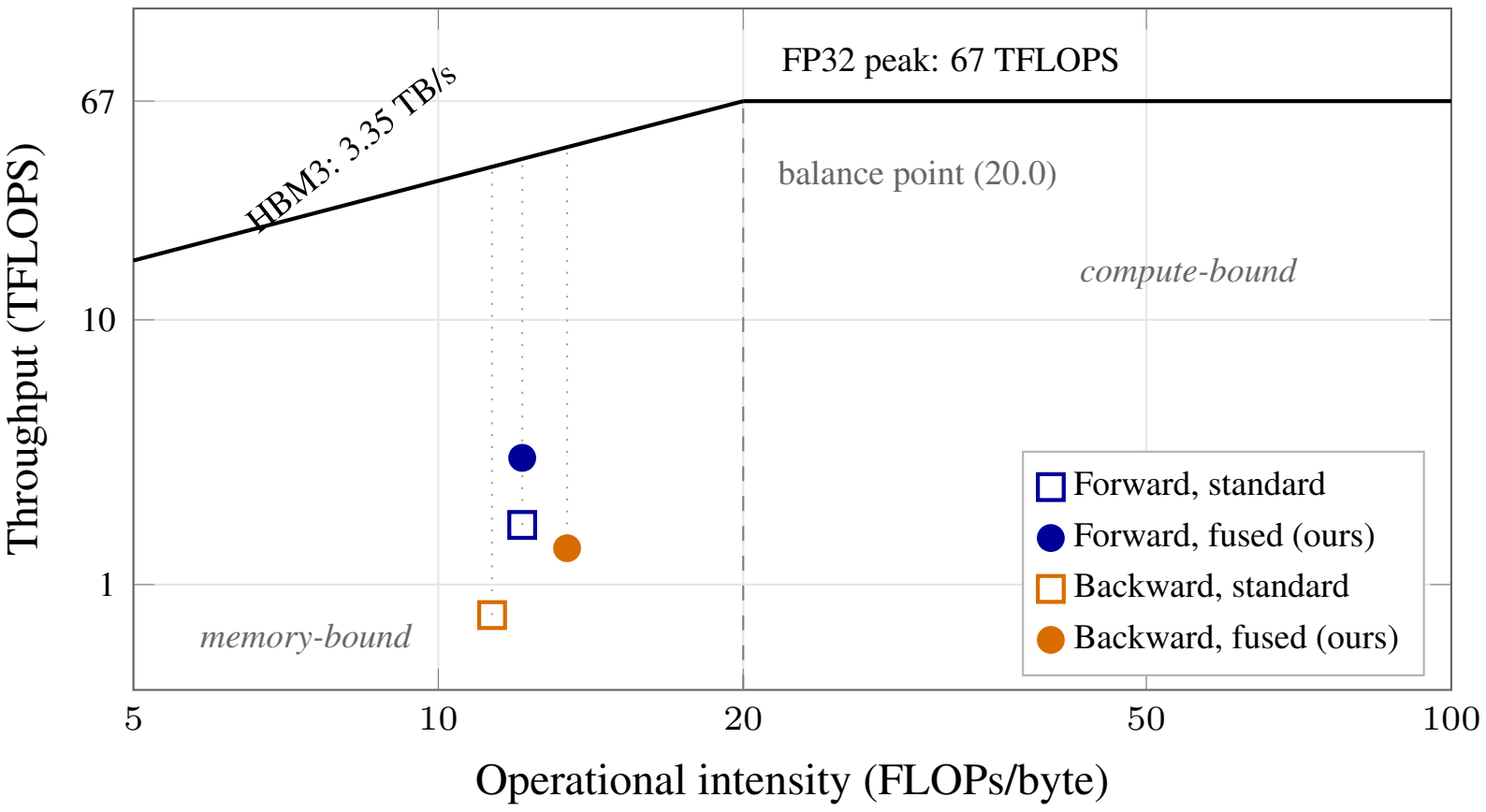
\begin{figure}[t]
  \centering
  \begin{tikzpicture}
    \begin{loglogaxis}[
        width=0.78\linewidth, height=6.4cm,
        xlabel={Operational intensity (FLOPs/byte)},
        ylabel={Throughput (TFLOPS)},
        xmin=5, xmax=100, ymin=0.4, ymax=150,
        grid=major, grid style={black!10},
        axis line style={black!60},
        tick label style={font=\scriptsize},
        label style={font=\footnotesize},
        log ticks with fixed point,
        xtick={5,10,20,50,100}, ytick={1,10,67},
        yticklabels={1,10,67},
        legend style={at={(0.98,0.02)}, anchor=south east, font=\scriptsize,
                      fill=white, draw=black!30, cells={anchor=west}},
        legend cell align=left,
      ]
      \addplot[black, thick, domain=5:20, samples=10, forget plot] {3.35*x};
      \addplot[black, thick, domain=20:100, samples=2, forget plot] {67};
      \addplot[black!50, dashed, forget plot] coordinates {(20, 0.4) (20, 67)};
      \addplot[black!35, dotted, forget plot] coordinates {(11.3, 0.767) (11.3, 37.9)};
      \addplot[black!35, dotted, forget plot] coordinates {(12.1, 1.68) (12.1, 40.5)};
      \addplot[black!35, dotted, forget plot] coordinates {(13.4, 1.372) (13.4, 44.9)};
      \addplot[only marks, mark=square, mark size=2.6pt, blue!60!black, thick]
        coordinates {(12.1, 1.68)};
      \addlegendentry{Forward, standard}
      \addplot[only marks, mark=*, mark size=2.6pt, blue!60!black]
        coordinates {(12.1, 3.01)};
      \addlegendentry{Forward, fused (ours)}
      \addplot[only marks, mark=square, mark size=2.6pt, orange!85!black, thick]
        coordinates {(11.3, 0.767)};
      \addlegendentry{Backward, standard}
      \addplot[only marks, mark=*, mark size=2.6pt, orange!85!black]
        coordinates {(13.4, 1.372)};
      \addlegendentry{Backward, fused (ours)}
      \node[font=\scriptsize, rotate=38] at (axis cs:8.2, 45) {HBM3: 3.35 TB/s};
      \node[font=\scriptsize, anchor=south west] at (axis cs:21, 70) {FP32 peak: 67 TFLOPS};
      \node[font=\scriptsize, black!60, anchor=west] at (axis cs:20.8, 35) {balance point (20.0)};
      \node[font=\scriptsize\itshape, black!60] at (axis cs:7.4, 0.62) {memory-bound};
      \node[font=\scriptsize\itshape, black!60] at (axis cs:55, 15) {compute-bound};
    \end{loglogaxis}
  \end{tikzpicture}
  \caption{Roofline placement of the PointConv $+$ Linear operator on the H100 SXM5 (FP32). Markers show achieved kernel-only throughput at $200{,}000$ points, computed from the FLOP counts of Sec.~\ref{std_th_flops} and the runtimes of Table~\ref{tab:kernel_metrics}; dotted verticals extend to the attainable memory-bound ceiling at each operational intensity. All variants sit well left of the $20.0$~FLOPs/byte balance point. Fusion raises the backward-pass intensity from $11.3$ to $13.4$ and nearly doubles achieved throughput in both passes, but the remaining gap to the roof shows that irregular neighborhood gathers still dominate.}
  \label{fig:roofline}
\end{figure}

All values lie below the balance point of $20.0$~FLOPs/byte, so the operation is \textbf{memory-bound} in every configuration; Figure~\ref{fig:roofline} places them on the H100 roofline together with the achieved kernel-only throughput derived from Table~\ref{tab:kernel_metrics}. For the standard implementation, the gap to peak bandwidth is compounded by inefficient memory access: scattered gathers, atomic updates during backpropagation, and inconsistent occupancy caused by thread divergence and register pressure. The fused implementation raises the backward-pass operational intensity from $11.3$ to $13.4$ by eliminating the $\nabla \mathbf{u}$ round-trip, bringing it closer to the compute-memory balance point, while the forward-pass intensity is unchanged and the forward gains come from improved execution efficiency (Sec.~\ref{emp_val_pointconv}).

\section{Experiments}
\label{experiments}

\subsection{Experimental Setup}
\label{exp_setup}
All experiments run on a single NVIDIA H100 SXM5 GPU (80~GB HBM3) with CUDA 11.8, PyTorch 2.7, and CUTLASS 3.x, in \texttt{float32} precision. Unless noted otherwise, we use the layer configuration of Section~\ref{emp_val} ($C_{\mathrm{in}} = C_{\mathrm{add}} = C_{\mathrm{mid}} = 16$, $C_{\mathrm{out}} = 64$) and vary the point cloud size from $5{,}000$ to $400{,}000$ points with $K = 64$ neighbors. We compare three implementations: (i) the \emph{standard} baseline, which runs the existing unfused PointConv CUDA kernel followed by a separate \texttt{torch.nn.Linear} layer dispatched to cuBLAS/ATen; (ii) the fused kernel \emph{without} the inverse KNN index mapping; and (iii) our optimized fused kernel with inverse KNN indices and CUTLASS GEMMs. End-to-end runtimes (Figures~\ref{fig:knn_inv} and~\ref{fig:benchmark_pointconv}) include PyTorch dispatch overhead, whereas Table~\ref{tab:kernel_metrics} reports kernel execution time only.
Each configuration is timed after 3 warm-up iterations and averaged over 10 repetitions. Synthetic point clouds are generated by sampling 3D coordinates from a standard normal distribution, and the $K$-nearest-neighbor graphs are constructed with PyKeOps~\citep{charlier2021pykeops}.

\subsection{Inverse KNN Index Mapping Results}
\label{emp_val_knn_inv}

\begin{figure}[ht]
  \centering
  \includegraphics[width=\linewidth]{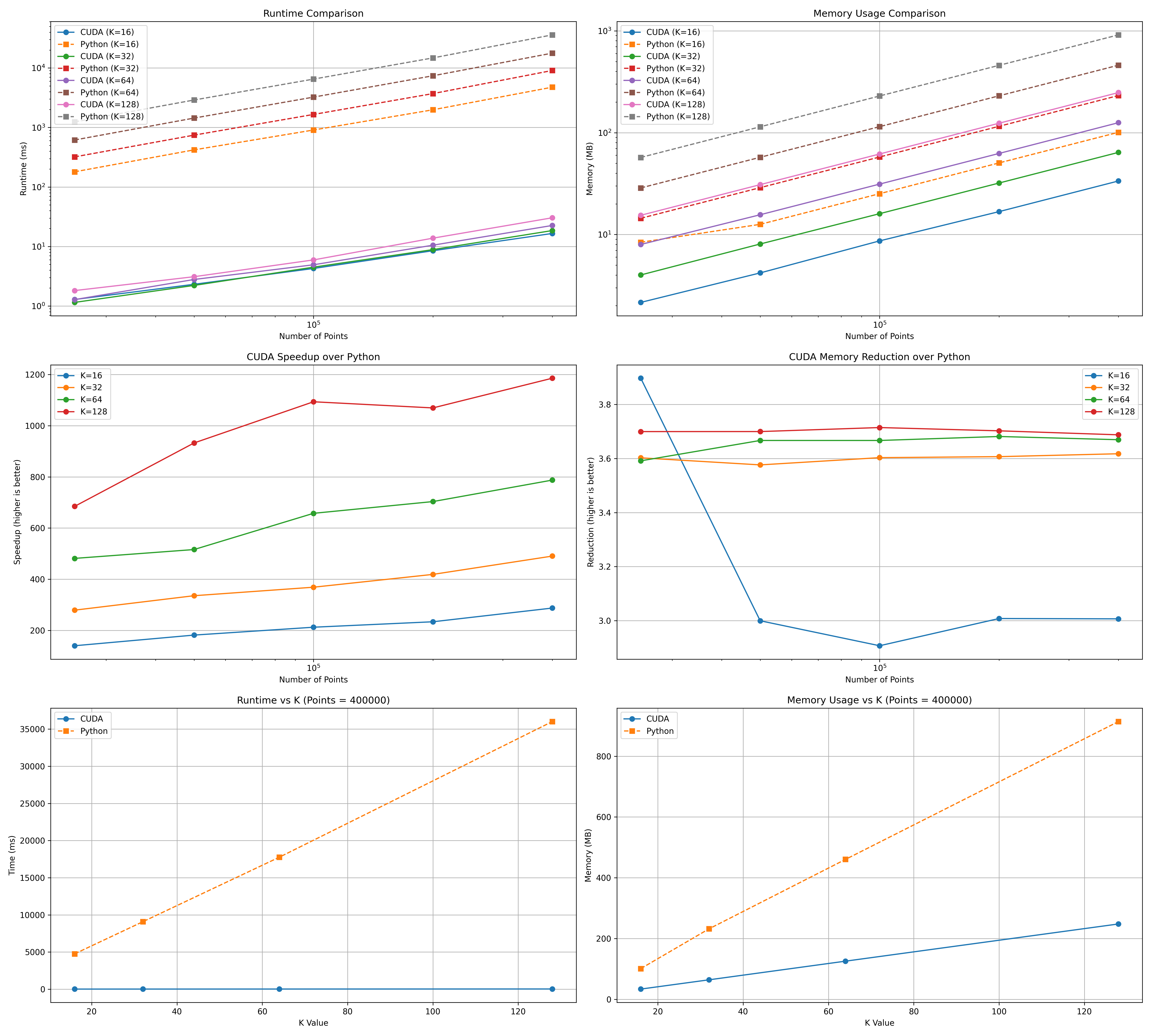}
  \caption{Benchmark results comparing CUDA and PyTorch implementations of the inverse KNN index construction across varying point counts and $K$ values.}
  \label{fig:knn_inv}
\end{figure}

As discussed in Sec.~\ref{knn_inv_ind}, to construct the inverse KNN index mapping, we implement a three-stage CUDA pipeline: build a histogram of references to each point, compute running sums for indexing, and fill inverse mappings in parallel. As shown in Fig.~\ref{fig:knn_inv}, our CUDA implementation achieves $150$--$1200\times$ runtime speedup and $3$--$3.8\times$ memory reduction compared to a naive PyTorch-based baseline, maintaining scalability across large point clouds (up to 400K points) and high neighbor counts ($K=128$). These improvements are critical for downstream tasks such as gradient propagation.

\begin{table}[t]
  \caption{Kernel-only runtimes and achieved occupancy for the standard and optimized implementations (200{,}000 points, $K=64$).}
  \label{tab:kernel_metrics}
  \centering
  \small
  \begin{tabular}{lcccc}
    \toprule
      & \makecell[l]{Standard Unfused \\ PConv + Linear \\ Layer Forward}
      & \makecell[l]{Optimized Fused \\ PConv + Linear \\ Layer Forward}
      & \makecell[l]{Standard Unfused \\ PConv + Linear \\ Layer Backward}
      & \makecell[l]{Optimized Fused \\ PConv + Linear \\ Layer Backward} \\
    \midrule
    Runtime (ms)   & 15.6 & 8.7 & 68.4  & 38.2  \\
    Occupancy (\%) & 25--100  & 100 & 13--100  & 100  \\
    \bottomrule
  \end{tabular}
\end{table}

\vspace{1em}
\subsection{PointConv Kernel Results}
\label{emp_val_pointconv}
\begin{figure}[ht]
  \centering
  \includegraphics[width=\linewidth]{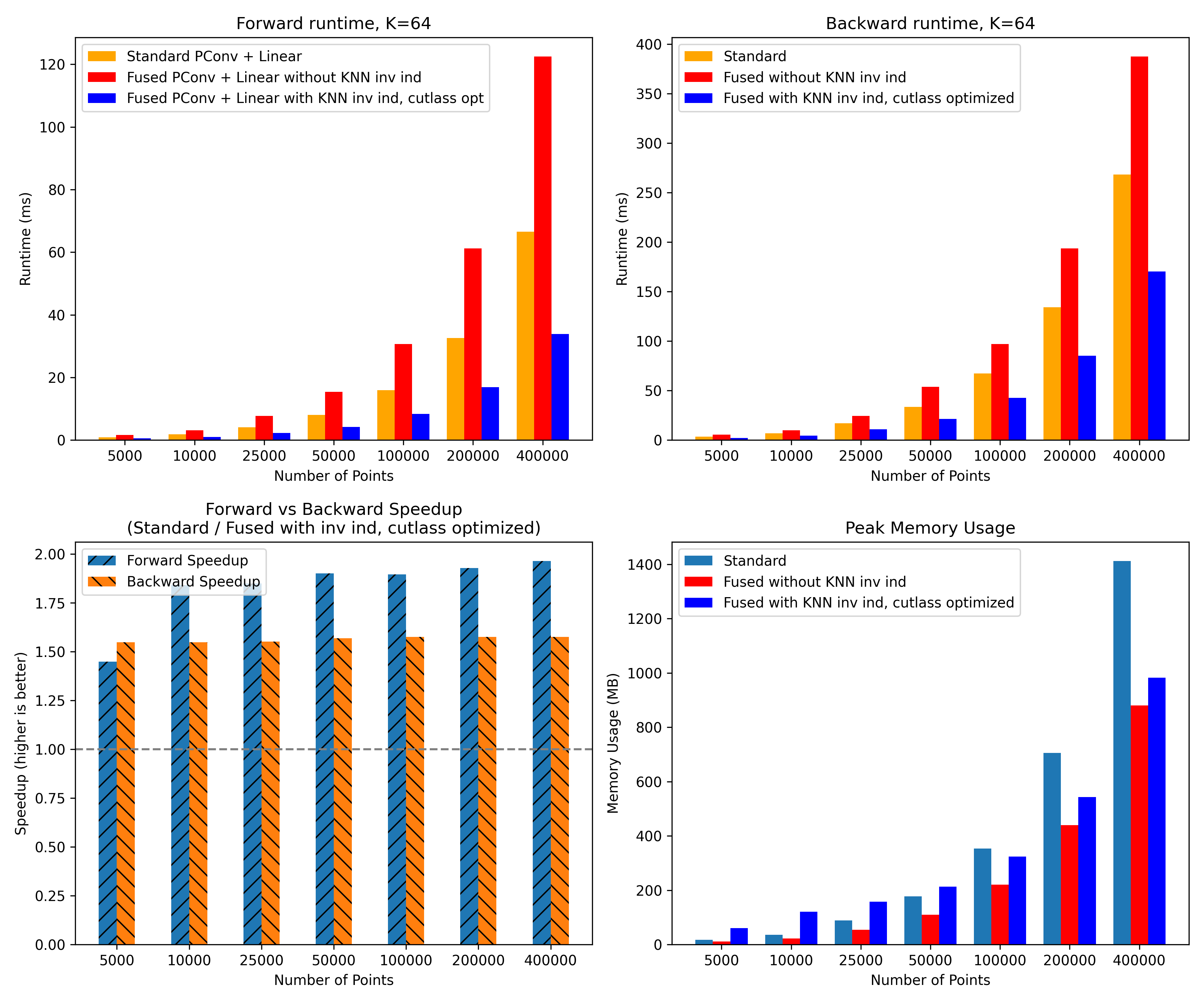}
  \caption{Benchmark results comparing the standard implementation, the fused kernel without inverse KNN indices, and the fused kernel with inverse KNN indices and CUTLASS optimization across varying point counts for $K=64$.}
  \label{fig:benchmark_pointconv}
\end{figure}

As shown in Figure~\ref{fig:benchmark_pointconv}, we compare the performance of three PointConv + Linear variants at $K=64$: a standard unfused baseline, a fused kernel without the inverse KNN index mapping, and our optimized fused kernel using the inverse KNN index mapping and CUTLASS acceleration. Our method consistently achieves the lowest runtime for both forward and backward passes, with forward speedups increasing from $1.45\times$ at 5{,}000 points to nearly $2\times$ at 400{,}000 points, while backward speedups hold steady at approximately $1.6\times$. Our method also uses less peak memory than the standard implementation at large point counts ($1.4\times$ lower at 400{,}000 points); at small sizes, the additional inverse-index buffers can outweigh the savings. We also record the occupancy and runtime of the kernels specifically, without considering the PyTorch abstraction layers and kernel launches as detailed in Table~\ref{tab:kernel_metrics}, the optimized fused kernel reduces forward runtime from 15.6\,ms to 8.7\,ms and backward runtime from 68.4\,ms to 38.2\,ms for 200,000 points. It also achieves 100\% occupancy in both passes, compared to variable occupancy (as low as 13\%) in the standard implementation. The variable occupancy arises because the unfused implementation dispatches its linear layer to GEMM and auxiliary kernels from the cuBLAS and ATen libraries.

\section{Discussion and Limitations}
\label{discussion}
The main limitation of our approach lies in the scattered gathering of neighborhood features: neighbor indices are data-dependent, so gathers touch non-contiguous addresses and cap achievable memory bandwidth even on an H100. As the roofline analysis shows (Figure~\ref{fig:roofline}), both passes remain memory-bound after fusion and achieved throughput still sits well below the memory roof: fusion removes intermediate round-trips and atomics, but it cannot regularize the access pattern itself. Future work will explore asynchronous neighborhood gathering (e.g., Hopper's asynchronous copy engines) and double buffering to overlap gathers with GEMM computation.

Our evaluation is also deliberately operator-level. We benchmark a single PointConv $+$ Linear layer configuration on synthetic Gaussian point clouds using one GPU; performance on real scans may differ, since neighborhood overlap, which governs both atomic contention in the baseline and inverse-index segment lengths in our method, depends on the point distribution. Integrating the kernels into full point-based networks and measuring end-to-end training time and task accuracy on standard 3D benchmarks remains future work. Finally, the peak-memory advantage of our method only materializes at larger point counts; below roughly $10^5$ points, the inverse-index buffers outweigh the savings (Figure~\ref{fig:benchmark_pointconv}). The runtime gains, however, hold at all sizes: even at $5{,}000$ points our method is $1.45\times$ faster in the forward pass and about $1.6\times$ faster in the backward pass (Sec.~\ref{emp_val_pointconv}).

\section{Conclusion}
\label{conclusion}
With our fused PointConv + Linear kernel, we demonstrate that combining kernel fusion, CUTLASS-based compute, and inverse KNN index mapping can substantially improve both throughput and memory efficiency for point cloud processing. Our approach achieves up to $1.9\times$ forward and $1.6\times$ backward speedups over the standard implementation, while reducing redundant DRAM traffic. These gains are especially notable given the memory-bound nature of PointConv operations. We anticipate that the techniques developed here will generalize to other point-based architectures for efficient spatial learning at scale.

\bibliographystyle{plainnat}
\bibliography{references}

\appendix

\section{Tile Mapping Analysis on H100}
\label{app:tile_mapping}

\subsection{PointConv Batched GEMM}
\label{subsubsec:tile_mapping_pconv}

We implement PointConv as a batch of small matrix multiplications for each output point in the point cloud. For each output point $\mathbf{p}_n$, we compute:
\begin{equation}
\mathbf{u}_{\mathbf{p}_n} = \mathbf{Z}_{\mathbf{p}_n}^{\top} \mathbf{H}_{\mathbf{p}_n}, \quad \mathbf{u}_{\mathbf{p}_n} \in \mathbb{R}^{C_{\mathrm{concat}} \times C_{\mathrm{mid}}}
\end{equation}
where $\mathbf{Z}_{\mathbf{p}_n} \in \mathbb{R}^{K \times C_{\mathrm{concat}}}$ stacks the concatenated neighbor features $\mathbf{z}_{\mathbf{p}_n}(\mathbf{p}_i)$ of the $K$ neighbors $\mathbf{p}_i \in \mathcal{N}(\mathbf{p}_n)$, and $\mathbf{H}_{\mathbf{p}_n} \in \mathbb{R}^{K \times C_{\mathrm{mid}}}$ stacks the kernel weights $\mathbf{h}(\mathbf{p}_i - \mathbf{p}_n)$, with $K = 64$, $C_{\mathrm{concat}} = 32$, and $C_{\mathrm{mid}} = 16$. This approach generates $B \cdot N_{\mathrm{out}} = 1 \cdot 400{,}000 = 400{,}000$ small GEMMs, each with GEMM tile dimensions $M_g = 32$, $N_g = 16$, $K_g = 64$ (we subscript the conventional GEMM shape symbols with $\mathbf{g}$ to avoid confusion with the point count $N$ and neighborhood size $K$). We use CUTLASS's \texttt{GemmBatched} operator with \texttt{OpClassSimt} using a threadblock tile of $64 \times 64 \times 8$, warp tile of $32 \times 32 \times 8$, and instruction tile of $1 \times 1 \times 1$. Each small GEMM fits within a single threadblock, with each threadblock using 4 warps (128 threads) to compute a $32 \times 16$ output tile, requiring 400,000 threadblocks for the entire batch. On the H100 GPU with 132 SMs and approximately 6 SIMT threadblocks per SM, the GPU can process $132 \times 6 = 792$ threadblocks concurrently, resulting in $\lceil 400{,}000 / 792 \rceil = \textbf{505}$ scheduling rounds to complete the operation.

\vspace{0.5em}

CUTLASS's \texttt{GemmBatched} is particularly useful for the PointConv stage, where we must compute 400,000 small GEMMs of uniform shape. Instead of facing the overhead of launching a separate kernel for each GEMM, \texttt{GemmBatched} adds only a single kernel launch to process the entire batch, greatly reducing CPU-side launch latency. Each GEMM is computed independently within the kernel using batch indexing. As each input and output matrix in a single GEMM fits entirely in shared memory (\textasciitilde14\,KB per GEMM), the batched kernel benefits from low-latency memory access and reduced DRAM bandwidth pressure, making it highly efficient on the H100's memory hierarchy.

\subsection{Linear Layer GEMM}
\label{subsubsec:tile_mapping_h100}

We also examine the final linear layer stage, which computes $\mathbf{x}'_{\mathbf{p}_n} = \mathbf{W}_{\mathrm{lin}}\, \mathbf{u}_{\mathbf{p}_n} + \mathbf{b}_{\mathrm{lin}}$ for all output points in one matrix multiplication:
\begin{equation}
\mathbf{x}' = \mathbf{u} \cdot \mathbf{W}_{\mathrm{lin}}^{\top} + \mathbf{b}_{\mathrm{lin}}, \quad
\mathbf{x}' \in \mathbb{R}^{400{,}000 \times 64},
\end{equation}
where the rows of $\mathbf{u} \in \mathbb{R}^{400{,}000 \times 512}$ are the flattened $\mathbf{u}_{\mathbf{p}_n}$.

This corresponds to a GEMM with $M_g = 400{,}000$ (number of output points), $N_g = 64$ (output channels), and $K_g = 512$ (the flattened feature dimension $T = C_{\mathrm{concat}} \cdot C_{\mathrm{mid}} = 32 \cdot 16$). We use CUTLASS's \texttt{Gemm} operator with \texttt{OpClassSimt} and threadblock tile of $64 \times 64 \times 8$ and warp tile of $32 \times 32 \times 8$.

In our tile mapping analysis, we require $400{,}000 / 64 = 6250$ threadblocks along the $M_g$ dimension and $64 / 64 = 1$ threadblock along the $N_g$ dimension, totaling \textbf{6250 threadblocks}, each computing a $64 \times 64$ output tile. Each threadblock uses 4 warps (128 threads), arranged in a $2 \times 2$ warp tile layout, with each warp computing a $32 \times 32$ tile. The H100 has 132 SMs, each capable of running $\sim$6 threadblocks concurrently for SIMT-based GEMMs, allowing up to $132 \times 6 = 792$ blocks in flight. Executing all 6250 blocks therefore requires $\lceil 6250 / 792 \rceil = \textbf{8}$ scheduling rounds.

\section{Detailed DRAM Traffic Accounting}
\label{app:dram_traffic}

This appendix derives the per-tensor traffic behind Table~\ref{tab:dram_traffic}. All tensors use \texttt{float32} (4 bytes) with $B = 1$, $N = N_{\mathrm{out}} = 400{,}000$, $K = 64$, $C_{\mathrm{in}} = C_{\mathrm{add}} = C_{\mathrm{mid}} = 16$, and $C_{\mathrm{out}} = 64$.

\paragraph{Forward pass (identical for both implementations)}
\begin{itemize}
  \item \textbf{Read:}
    \begin{itemize}
      \item $\mathbf{x}$: $B \times N \times C_{\mathrm{in}} \times 4 = 1 \times 400{,}000 \times 16 \times 4 = 25.6$ MB
      \item $\mathbf{g}$: $B \times N_{\mathrm{out}} \times K \times C_{\mathrm{add}} \times 4 = 1 \times 400{,}000 \times 64 \times 16 \times 4 = 1638.4$ MB
      \item $\mathbf{h}$: $B \times N_{\mathrm{out}} \times K \times C_{\mathrm{mid}} \times 4 = 1 \times 400{,}000 \times 64 \times 16 \times 4 = 1638.4$ MB
      \item $\mathcal{N}$: $B \times N_{\mathrm{out}} \times K \times 4 = 1 \times 400{,}000 \times 64 \times 4 = 102.4$ MB
      \item $\mathbf{W}_{\mathrm{lin}}$: $512 \times 64 \times 4 = 131$ KB, \quad $\mathbf{b}_{\mathrm{lin}}$: $64 \times 4 = 256$ B
    \end{itemize}
  \item \textbf{Write:}
    \begin{itemize}
      \item $\mathbf{u}$: $B \times N_{\mathrm{out}} \times (C_{\mathrm{concat}} \cdot C_{\mathrm{mid}}) \times 4 = 1 \times 400{,}000 \times 512 \times 4 = 819.2$ MB
      \item $\mathbf{x}'$: $B \times N_{\mathrm{out}} \times C_{\mathrm{out}} \times 4 = 1 \times 400{,}000 \times 64 \times 4 = 102.4$ MB
    \end{itemize}
\end{itemize}
\textbf{Total:} $4326.5\ \text{MB} \approx 4.33\ \text{GB}$.

\paragraph{Backward pass, standard implementation}
The unfused backward pass runs in two stages; every gradient tensor has the same shape and size as its forward counterpart above.

\textbf{Stage 1: linear-layer backward}
\begin{itemize}
  \item \textbf{Read:}
    \begin{itemize}
      \item $\nabla \mathbf{x}'$: 102.4 MB
      \item $\mathbf{u}$: 819.2 MB
      \item $\mathbf{W}_{\mathrm{lin}}$: 131 KB
    \end{itemize}
  \item \textbf{Write:}
    \begin{itemize}
      \item $\nabla \mathbf{u}$: 819.2 MB
      \item $\nabla \mathbf{W}_{\mathrm{lin}}$: 131 KB, \quad $\nabla \mathbf{b}_{\mathrm{lin}}$: 256 B
    \end{itemize}
\end{itemize}

\textbf{Stage 2: PointConv backward}
\begin{itemize}
  \item \textbf{Read:}
    \begin{itemize}
      \item $\nabla \mathbf{u}$: 819.2 MB (re-read from global memory)
      \item $\mathbf{x}$: 25.6 MB, \quad $\mathcal{N}$: 102.4 MB
      \item $\mathbf{g}$: 1638.4 MB, \quad $\mathbf{h}$: 1638.4 MB
    \end{itemize}
  \item \textbf{Write:}
    \begin{itemize}
      \item $\nabla \mathbf{x}$: 25.6 MB
      \item $\nabla \mathbf{g}$: 1638.4 MB, \quad $\nabla \mathbf{h}$: 1638.4 MB
    \end{itemize}
\end{itemize}
\textbf{Total:} $9267.5\ \text{MB} \approx 9.27\ \text{GB}$. The $2 \times 819.2$~MB round-trip of $\nabla \mathbf{u}$ between the two stages accounts for the traffic gap to the fused implementation.

\paragraph{Backward pass, fused implementation}
The two fused backward kernels (Algorithms~\ref{alg:fused_backward} and~\ref{alg:input_only_backward}) run in a single stage: the intermediate gradient $\nabla \mathbf{u}$ is computed and consumed entirely in shared memory and never touches DRAM.
\begin{itemize}
  \item \textbf{Read:}
    \begin{itemize}
      \item $\nabla \mathbf{x}'$: 102.4 MB
      \item $\mathbf{x}$: 25.6 MB, \quad $\mathcal{N}$: 102.4 MB
      \item $\mathbf{g}$: 1638.4 MB, \quad $\mathbf{h}$: 1638.4 MB
      \item $\mathbf{u}$: 819.2 MB
      \item $\mathbf{W}_{\mathrm{lin}}$: 131 KB
      \item $\texttt{inv\_neighbors}$: 102.4 MB, \quad $\texttt{inv\_k}$: 102.4 MB
      \item $\texttt{inv\_idx}$: $B \times (N + 1) \times 4 = 1 \times 400{,}001 \times 4 \approx 1.6$ MB
    \end{itemize}
  \item \textbf{Write:}
    \begin{itemize}
      \item $\nabla \mathbf{x}$: 25.6 MB
      \item $\nabla \mathbf{g}$: 1638.4 MB, \quad $\nabla \mathbf{h}$: 1638.4 MB
      \item $\nabla \mathbf{W}_{\mathrm{lin}}$: 131 KB, \quad $\nabla \mathbf{b}_{\mathrm{lin}}$: 256 B
    \end{itemize}
\end{itemize}
\textbf{Total:} $7835.5\ \text{MB} \approx 7.84\ \text{GB}$.

\end{document}